\documentclass[10pt,twocolumn,letterpaper]{article}
\usepackage[pagenumbers]{cvpr}

\usepackage{times}
\usepackage{graphicx}
\usepackage{amsmath,amssymb}
\usepackage{booktabs,multirow}
\usepackage{microtype}
\usepackage{tikz}
\usetikzlibrary{arrows.meta,positioning,calc,fit,backgrounds}
\usepackage{pgfplots}
\pgfplotsset{compat=1.18}

\usepackage{xcolor}
\definecolor{cvprblue}{rgb}{0.21,0.49,0.74}
\usepackage{caption}
\usepackage{cuted}
\usepackage{placeins}
\usepackage[pagebackref,breaklinks,colorlinks,allcolors=cvprblue]{hyperref}

\usepackage{marvosym}

\graphicspath{{figures/}}

\def\confName{CVPR}
\def\confYear{2027}
\title{CutTex: Sharp Heat Kernel Textures via Learnable Cuts and Heights}

\author{
Heyuan Li$^{1}$, Xiaoning Huang$^{1}$, Shujian Yu$^{1}$, Fan Yang$^{2}$, Xiao Cao$^{3}$,\\
Haolin Liu$^{4}$, Chunchao Guo$^{4}$,
Yuda Qiu\textsuperscript{1,\Letter},
Xiaoguang Han\textsuperscript{1,5,\Letter}\\[3pt]
$^{1}$SSE, CUHKSZ \quad
$^{2}$NTU \quad
$^{3}$NUS \quad
$^{4}$Tencent \quad
$^{5}$FNii-Shenzhen
}

\begin{document}
\maketitle

\begingroup
\renewcommand{\thefootnote}{\Letter}
\footnotetext[1]{\vspace{-2mm}Corresponding authors.}
\endgroup

\begin{strip}
\centering
\vspace{-5em}
\includegraphics[width=\textwidth]{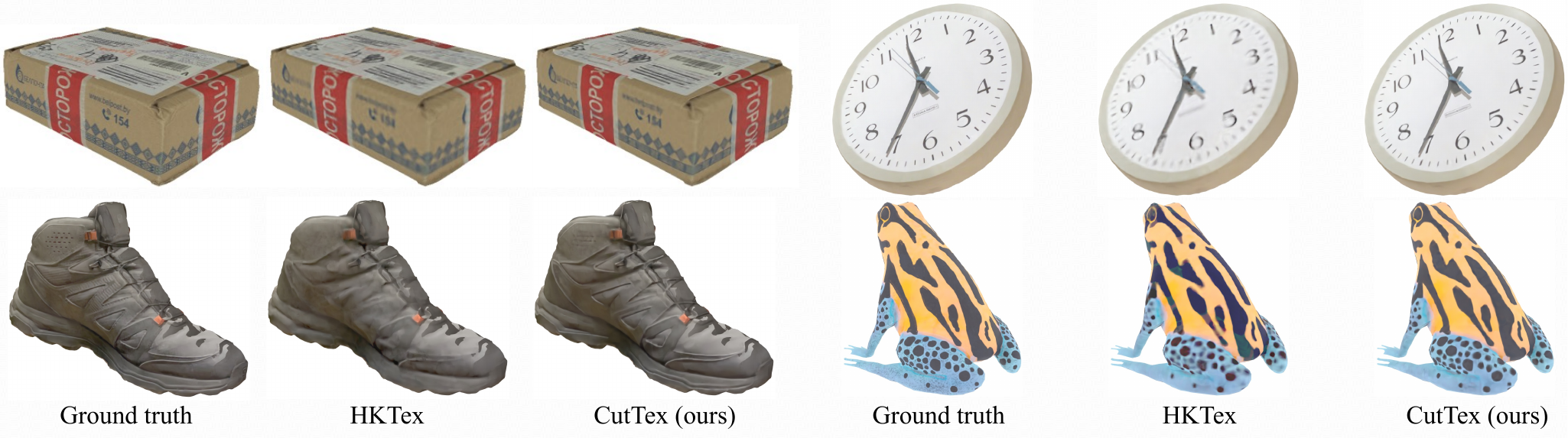}
\vspace{-1em}
\begingroup
\captionsetup{hypcap=false}
\captionof{figure}{CutTex captures fine texture details and sharp color boundaries using learnable cuts and virtual-height blending. }
\label{fig:teaser}
\endgroup
\end{strip}

\begin{abstract}
Heat Kernel Textures (HKTex)~\cite{foti2026hktex} represents mesh appearance directly on the surface using learnable anisotropic heat kernels, avoiding UV seams and parameterization distortion.
However, their approximately elliptical footprints and gradually decaying responses leak color across sharp boundaries, resulting in blur and artifacts.
HKTex uses signed color residuals to compensate for this leakage, but doing so can trigger chains of compensatory updates among overlapping kernels, propagating errors into surrounding regions; clamping out-of-range RGB values further blocks gradients.
We introduce CutTex, which learns a cut line for each kernel to cut away unwanted color influence and capture sharp transitions in text, barcodes, and high-contrast graphics.
Instead of signed color residuals, CutTex blends directly learned RGB colors in \([0,1]\).
To retain flexible control over this blend, we introduce learnable virtual heights: higher kernels suppress lower kernels' color contributions, providing layer-like control without changing geometry.
We adapt HKTex's optimization to the augmented kernels and store cut parameters only for kernels that use them, limiting storage overhead.
Experiments demonstrate improved reconstruction quality on both objects with sharp texture boundaries and general textured objects.
Our code is publicly available at \url{https://github.com/lhyfst/CutTex}.
\end{abstract}

\section{Introduction}
\label{sec:intro}

UV texture maps traditionally encode mesh appearance in 2D images through surface parameterization~\cite{sander2001texture,sheffer2005abf++,knodt2023joint}.
However, designing a good UV atlas, manually or automatically, requires difficult trade-offs among seams, distortion, and texel density, complicating texture authoring and filtering~\cite{levy2023least, li2018optcuts}.
Inspired by the learnable primitives of 3D Gaussian Splatting~\cite{kerbl20233dgs}, Heat Kernel Textures (HKTex)~\cite{foti2026hktex} instead represents appearance using anisotropic heat kernels defined directly on the mesh.
Their responses follow the mesh's intrinsic geometry, while their centers move along the surface as their shapes and colors are jointly optimized, yielding a continuous texture representation without UV seams or parameterization distortion.

Despite these advantages, HKTex struggles to represent sharp color boundaries.
Its kernels have approximately elliptical footprints in locally flat regions, with learnable orientation and elongation.
Increasing sharpness steepens the elliptical edge but does not introduce a straight boundary.
Yet straight color boundaries are common in text, barcodes, and high-contrast graphics; even curved boundaries appear nearly straight at the scale of a local kernel.
Although a carefully arranged set of sharp kernels might approximate these transitions, obtaining such a configuration during fitting remains challenging.
In practice, fitted kernels often remain rounded with gradually decaying responses, allowing color to bleed across boundaries and producing blur and artifacts.

We introduce \textit{a learnable cut line} to give boundary-crossing kernels a straight edge (Fig.~\ref{fig:cut_lines}).
Defined relative to the kernel center, the line cuts away unwanted color influence on one side while preserving coverage on the other.
Its orientation and offset are optimized to align with the local color boundary, allowing the kernel to capture the edge directly rather than relying on coordinated kernel placement.
Neighboring kernels capture curved boundaries through cuts aligned with local tangents.
We retain one cut per kernel and use splitting to resolve finer boundary structure, rather than adding multiple cuts or complex curves to individual kernels.
Cut parameters are stored only for enabled kernels, avoiding unnecessary storage overhead.

\begin{figure}[t]
  \centering
  \includegraphics[width=\columnwidth]{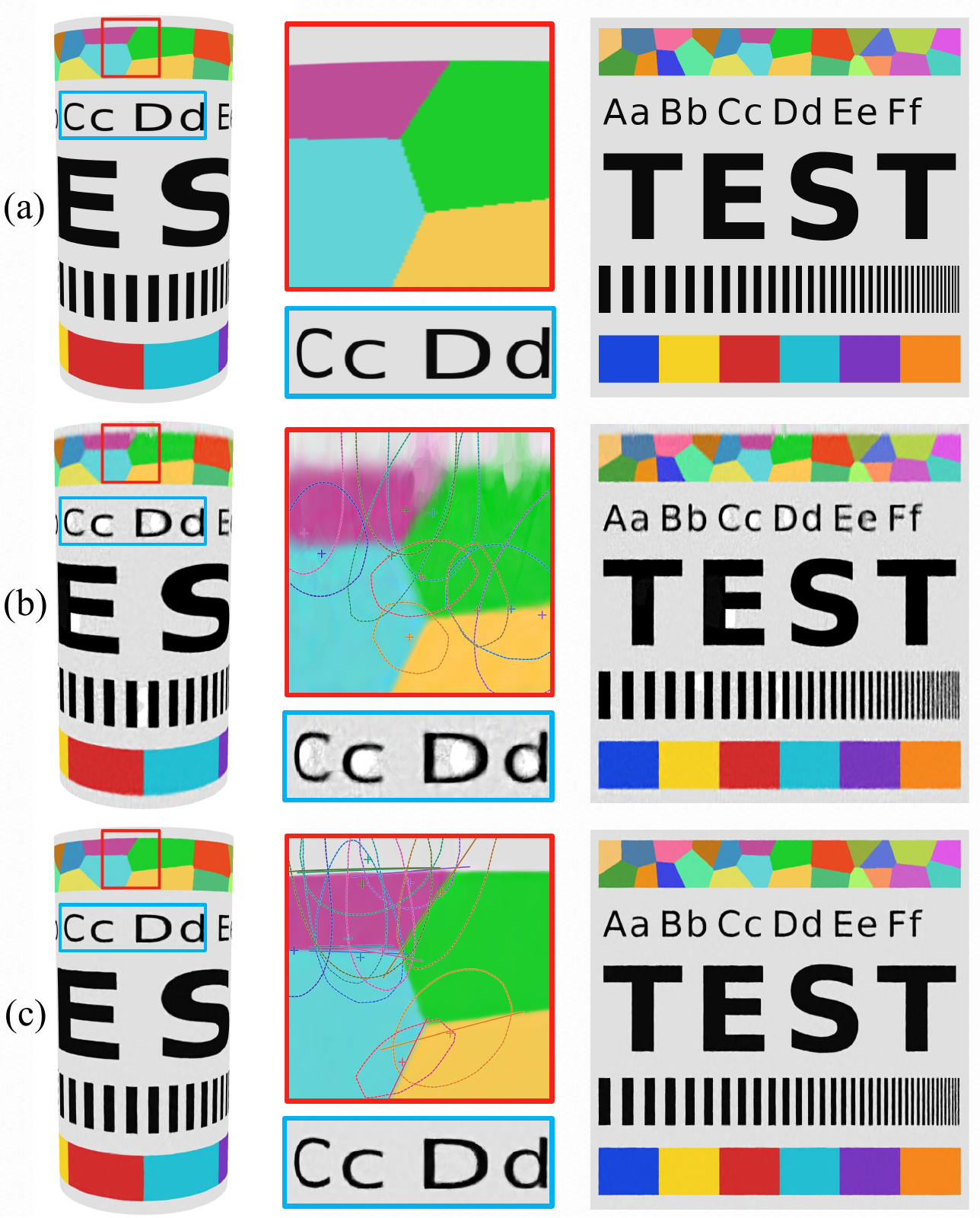}
\caption{Texture fitting on a cylindrical mesh.
Rows: (a) GT from the input UV texture, (b) HKTex, and (c) CutTex (ours).
Columns: mesh renderings, local close-ups, and UV texture maps.
Red insets show the ten most influential local kernels near color boundaries.
Blue insets highlight boundary artifacts leaking into neighboring regions;
RGB overshoots clamped to white receive zero gradients through saturated channels.}
\vspace{-1em}
  \label{fig:intro}
\end{figure}

HKTex also produces artifacts that extend beyond color boundaries into surrounding regions (Fig.~\ref{fig:intro}(b)).
This behavior is linked to its signed-residual color formulation: each kernel contributes a residual in \([-1,1]\), which is blended with neighboring residuals and added to a base color.
A kernel can compensate for a neighbor's error in their overlap, but this correction also affects other regions, triggering further compensation along chains of overlapping kernels.
A local boundary error can thus spread into a larger area.
Clamping the resulting RGB values to \([0,1]\) further blocks gradients in saturated regions, making these artifacts harder to correct.

We replace signed residuals with directly learned RGB colors in \([0,1]\), thereby removing positive--negative residual cancellation and keeping the blended output in range.
Yet averaging these colors still allows a mixed-color kernel to contaminate neighboring regions.
We therefore introduce \textit{a learnable virtual height} for each kernel to control its influence during blending without changing geometry.
Relative-height gating allows kernels of similar height to blend while strongly attenuating those far below the local reference, creating a learnable virtual-layer effect.
Correctly colored kernels can thus rise above mixed-color kernels and suppress their contributions (Fig.~\ref{fig:ablation}(c,d)).
This mechanism complements our cuts: a kernel with a higher virtual height, aligned with one side of a boundary, can dominate overlapping lower kernels, reducing the need for precisely matched kernel supports across the boundary.
Suppressed kernels may also become eligible for contribution-based pruning as their accumulated contributions diminish.

To optimize the augmented representation, we extend HKTex's training to jointly learn the cut and height parameters and adapt kernel refinement to local color structure.
Our contributions are threefold:
\begin{itemize}
    \item We introduce learnable cut lines that allow kernels to capture sharp color boundaries effectively.
    \item We introduce learnable virtual heights for blending bounded RGB colors, enabling layer-like control.
    \item We adapt HKTex's optimization to the augmented kernels and demonstrate clear improvements over HKTex in reconstructing high-frequency details and sharp color boundaries.
\end{itemize}

\section{Related Work}
\label{sec:related_work}

\paragraph{Surface texture representations.}
UV atlases store surface appearance in 2D images, while Ptex~\cite{burley2008ptex} and Mesh Colors~\cite{yuksel2010meshcolors} avoid global unwrapping by associating color samples with mesh elements.
Continuous neural representations offer an alternative: Texture Fields~\cite{oechsle2019texturefields} regress color from 3D positions, with Fourier features~\cite{tancik2020fourier} and multiresolution hash encodings~\cite{mueller2022instant} providing effective inputs for coordinate-based networks.
To incorporate surface structure, Intrinsic Neural Fields~\cite{koestler2022intrinsic} use Laplace--Beltrami eigenfunctions, whereas MeshFeat~\cite{mahajan2024meshfeat} learns multiresolution features attached to mesh vertices.
NeuTex~\cite{xiang2021neutex} instead learns a mapping to a 2D texture domain, and TexF~\cite{wang2026texf} organizes texture attributes in surface-derived sparse voxels for compression.
These methods explore where appearance is stored and how it is queried; our focus is sharp-boundary expression within an explicit surface-kernel representation.

\paragraph{Heat-kernel surface textures.}
HKTex~\cite{foti2026hktex} represents appearance with anisotropic heat kernels whose positions and parameters are optimized directly on the mesh.
Subsequent work explores evaluation and fitting efficiency.
LocalHK and ThermalRF~\cite{he2026accelerating} replace mesh eigensystems with local unfolding or randomized thermal features while retaining HKTex's color composition and training framework.
Du and Ma~\cite{du2026compact} study compact fitting through matched-update controls and conditional color optimization.
These works primarily address evaluation and fitting efficiency; CutTex instead targets sharp color boundaries through learnable cuts and virtual-height-controlled blending.

\paragraph{Gaussian and boundary-aware primitives.}
3D Gaussian Splatting~\cite{kerbl20233dgs} combines learnable anisotropic primitives with adaptive density control and depth-ordered alpha compositing.
GaussianImage~\cite{zhang2024gaussianimage} and Image-GS~\cite{zhang2025imagegs} adapt Gaussian primitives to 2D image representation, using accumulated color summation and normalized top-contributor blending, respectively.
When used to encode mesh UV textures, these image-space representations still require the surface-to-image mapping.
GStex~\cite{rong2025gstex} enriches planar splats with local textures to decouple appearance detail from primitive count.
Deformable Radial Kernel Splatting~\cite{huang2025drk} further extends primitive expressiveness through learnable contours and edge sharpness.
Explicit boundaries also underpin Diffusion Curves~\cite{orzan2008diffusion}, which define colors along curves and diffuse them over a 2D domain.
CutTex instead learns cuts on mesh-bound heat kernels and controls their RGB blending through virtual heights independent of geometric depth.

\section{Preliminaries}
\label{sec:preliminaries}

\paragraph{Kernel representation.}
We briefly review HKTex~\cite{foti2026hktex} and follow its notation.
Given a fixed mesh \(\mathcal M\), HKTex represents surface appearance with a collection of \(S\) learnable kernels, \(\mathcal K=\{\kappa_s\}_{s=1}^{S}\).
Each kernel is parameterized as
\begin{equation}
    \kappa_s =
    \bigl(\mathbf p_s^\star,\theta_s,\eta_s,\tau_s,\varsigma_s,\mathbf c_s\bigr),
    \label{eq:hktex_parameters}
\end{equation}
where \(\mathbf p_s^\star\) is the heat source position, \(\theta_s\) and \(\eta_s\) control diffusion orientation and anisotropy, \(\tau_s\) controls the effective kernel scale, \(\varsigma_s\) controls sharpness, and \(\mathbf c_s\) is the color parameter.
Source positions lie on the mesh and are stored using triangle indices and barycentric coordinates.

\paragraph{Kernel response.}
Let \(\widetilde h_{t,s}(\mathbf p)\) denote the source-normalized, distance-weighted heat response of kernel \(\kappa_s\) at a surface point \(\mathbf p\).
HKTex evaluates this response using precomputed spectral bases and interpolation on the mesh.
With diffusion time \(t\) fixed, its spatial influence is controlled by a rescaled sigmoid filter:
\begin{equation}
\begin{aligned}
    \alpha_s(\mathbf p)
    &=
    \frac{
        \xi_s\bigl(\widetilde h_{t,s}(\mathbf p)\bigr)-\xi_s(0)
    }{
        \xi_s(1)-\xi_s(0)
    },\\
    \xi_s(u)
    &= \sigma\bigl(\varsigma_s(u-\tau_s)\bigr),
\end{aligned}
\label{eq:hktex_response}
\end{equation}
where \(\sigma\) is the sigmoid function.
Increasing \(\tau_s\) shrinks the effective footprint, while increasing \(\varsigma_s\) steepens its boundary transition.

\paragraph{Color formation.}
For each query point, HKTex selects the \(K_c\) kernels with the largest responses from a local candidate set, denoted by \(\mathcal K(\mathbf p)\).
The kernel colors \(\mathbf c_s\in[-1,1]^3\) encode signed residuals relative to a global base color \(\mathbf c_{\mathrm{base}}\in[0,1]^3\).
Following the released implementation, the final RGB color is
\begin{equation}
    C(\mathbf p)=
    \operatorname{clamp}_{[0,1]}\!\left[
        \mathbf c_{\mathrm{base}}
        +
        \frac{
            \sum_{s\in\mathcal K(\mathbf p)}
            \alpha_s(\mathbf p)\,\mathbf c_s
        }{
            \max\!\left(
                1,\sum_{s\in\mathcal K(\mathbf p)}\alpha_s(\mathbf p)
            \right)
        }
    \right],
    \label{eq:hktex_color}
\end{equation}
where clamping is applied independently to each channel.
This formulation allows overlapping kernels to make both additive and subtractive color corrections.

\paragraph{Optimization.}
The kernels and base color are optimized to fit surface color samples.
Source positions are updated along surface geodesics, while the remaining parameters are optimized with projection onto their valid ranges.
Adaptive density control prunes low-contribution kernels and clones or splits kernels with high reconstruction error, allocating capacity to regions that require finer detail.

\section{Method}
\label{sec:method}

\begin{figure*}[t]
    \centering
    \includegraphics[width=0.98\textwidth]{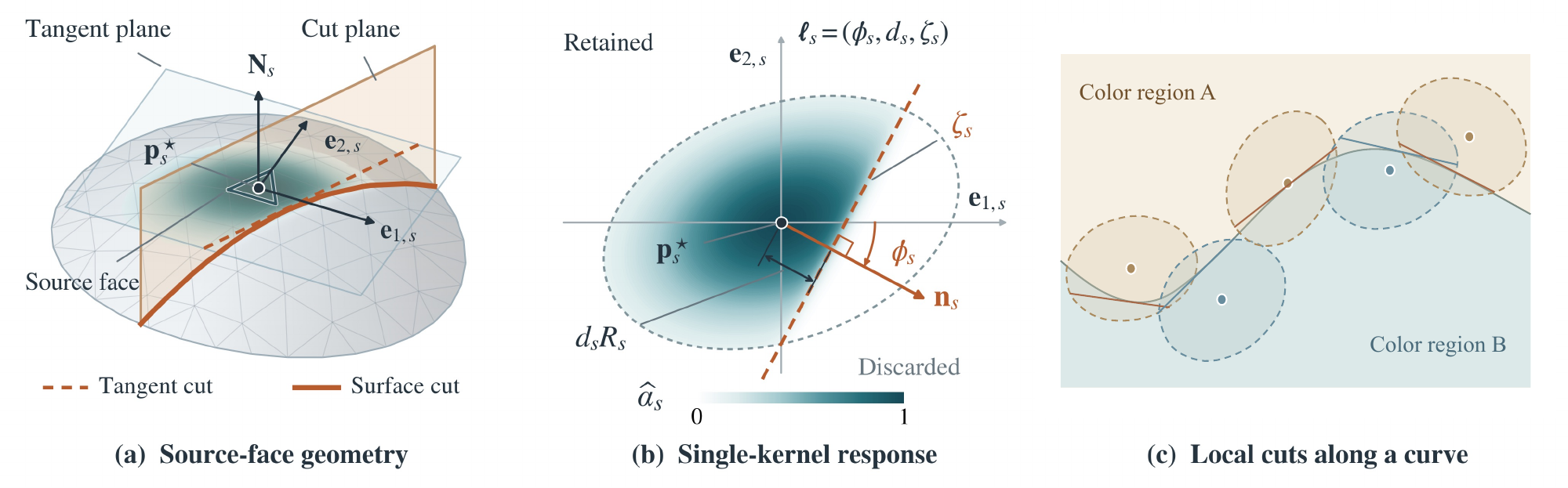}
    \caption{Learnable cut lines in CutTex (schematic).
    (a) A cut is defined in the source tangent frame. The cut plane intersects the tangent plane along the cut line and the mesh along the surface cut boundary.
    (b) Three learnable parameters specify the cut orientation, normalized offset, and sharpness, preserving kernel influence on one side while attenuating it on the other.
    (c) Neighboring kernels align their cuts with local tangents to follow a curved color boundary.}
    \label{fig:cut_lines}
\end{figure*}

\subsection{Overview}
\label{sec:overview}

CutTex augments HKTex with learnable cut lines and virtual heights to control kernel boundaries and color blending.
Following the notation in Sec.~\ref{sec:preliminaries}, we define each augmented kernel as
\begin{equation}
    \kappa_s =
    \bigl(
        \mathbf p_s^\star,\theta_s,\eta_s,\tau_s,\varsigma_s,
        \mathbf c_s,\boldsymbol{\ell}_s,h_s
    \bigr),
    \label{eq:cuttex_parameters}
\end{equation}
where \(\boldsymbol{\ell}_s\) parameterizes a cut line in the tangent plane at the kernel center, and \(h_s\) is a learnable virtual height that controls the kernel's influence relative to overlapping kernels.
We detail the cut-line formulation in Sec.~\ref{sec:cuts}, virtual-height blending in Sec.~\ref{sec:height_blending}, and the corresponding optimization and storage strategies in Sec.~\ref{sec:optimization}.

\subsection{Learnable Cut Lines}
\label{sec:cuts}

We equip boundary-crossing kernels with a learnable cut line, allowing their footprints to terminate at a color boundary while retaining coverage on the other side.
For each kernel \(\kappa_s\), we construct an orthonormal tangent frame \((\mathbf e_{1,s},\mathbf e_{2,s})\) from its source triangle, as illustrated in Fig.~\ref{fig:cut_lines}(a).
The first axis follows the triangle's first edge, and the second is \(\mathbf e_{2,s}=\mathbf N_s\times\mathbf e_{1,s}\), where \(\mathbf N_s\) is the unit face normal.

We parameterize each cut by its normal angle \(\phi_s\), normalized signed offset \(d_s\), and log-sharpness \(\zeta_s\):
\begin{equation}
\begin{gathered}
    \boldsymbol{\ell}_s=(\phi_s,d_s,\zeta_s),\\[2pt]
    \mathbf n_s=
    \cos\phi_s\,\mathbf e_{1,s}
    +\sin\phi_s\,\mathbf e_{2,s},\\[2pt]
    \mathbf n_s^\top(\mathbf p-\mathbf p_s^\star)=d_sR_s.
\end{gathered}
\label{eq:cut_line}
\end{equation}
The angle \(\phi_s\) determines the direction of the unit cut normal \(\mathbf n_s\) within the tangent plane, pointing toward the discarded side.
The last equation defines the cut line in this plane, placing it at a signed distance \(d_sR_s\) from the kernel center.
Points satisfying \(\mathbf n_s^\top(\mathbf p-\mathbf p_s^\star)<d_sR_s\) lie on the retained side.
Extending the line along the surface normal \(\mathbf N_s\) forms a perpendicular cut plane, whose intersection with the mesh gives the surface cut boundary shown in Fig.~\ref{fig:cut_lines}(a).

The auxiliary length \(R_s\) provides a local unit for the cut offset and transition sharpness.
Unlike the learnable threshold \(\tau_s\), which changes the heat-kernel footprint, \(R_s\) is estimated from the kernel's current spatial responses.

We implement the cut with a differentiable sigmoid mask:
\begin{equation}
    m_s(\mathbf p)=
    \sigma\!\left[
        e^{\zeta_s}
        \left(
            d_s-
            \frac{
                \mathbf n_s^\top(\mathbf p-\mathbf p_s^\star)
            }{R_s}
        \right)
    \right],
    \label{eq:cut_mask}
\end{equation}
where \(\sigma\) is the logistic sigmoid function and \(e^{\zeta_s}\) is the positive cut sharpness.
The mask approaches one on the retained side and zero on the discarded side, with a continuous transition across the cut line.
On the line, the sigmoid input is zero, giving \(m_s(\mathbf p)=0.5\).
Increasing \(\zeta_s\) at fixed \(d_s\) and \(R_s\) sharpens the transition without moving the line; its steepness per unit spatial distance is controlled by \(e^{\zeta_s}/R_s\).
As the kernel footprint evolves, we periodically refresh \(R_s\) and rescale the offset and sharpness accordingly.
The scale-update procedure is detailed in the supplementary material.

Fig.~\ref{fig:cut_lines}(b) shows how the cut creates a localized edge while preserving the original kernel's gradual decay on the retained side.
Smooth curved boundaries are locally nearly straight, so neighboring kernels can capture them with cuts aligned to local tangents, as illustrated in Fig.~\ref{fig:cut_lines}(c).
The cut-modulated response is
\begin{equation}
    \widehat{\alpha}_s(\mathbf p)=
    \begin{cases}
        \alpha_s(\mathbf p)m_s(\mathbf p),
        & \text{if the cut is enabled},\\
        \alpha_s(\mathbf p),
        & \text{otherwise}.
    \end{cases}
    \label{eq:cut_response}
\end{equation}
This modulation changes the kernel's spatial influence without modifying the underlying heat-kernel evaluator.
We select the top \(K_c\) kernels by their cut-modulated responses before applying virtual-height blending.
Cut parameters are stored only for cut-enabled kernels, avoiding unnecessary storage for kernels without cuts.

\subsection{Virtual-Height Blending}
\label{sec:height_blending}

HKTex uses signed color residuals to make additive and subtractive corrections to a global base color, as described in Eq.~\eqref{eq:hktex_color}.
This formulation allows overlapping kernels to compensate for one another.
However, a correction that reduces an error in one overlap also affects other regions covered by the same kernel, potentially triggering further compensatory updates and spreading a local boundary error.
Output clamping additionally blocks gradients in saturated color channels.

We replace these residuals with directly learned RGB colors, \(\mathbf c_s\in[0,1]^3\), removing reliance on positive--negative residual cancellation.
Yet response-based averaging can still allow a mixed-color kernel to contaminate neighboring regions.
We therefore introduce learnable virtual heights to control how strongly each overlapping kernel contributes to the blend.
Like overlapping drawing layers, higher kernels can suppress the color contributions of lower kernels.
The kernels remain on the mesh surface, and their heights affect only color-blending weights.

\begin{figure}[t]
  \centering
  \setlength{\fboxsep}{4pt}
  \includegraphics[width=0.98\columnwidth]{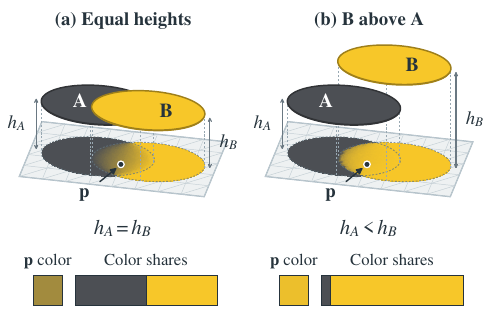}
    \caption{Virtual-height blending.
With fixed spatial coverage, (a) equal heights mix both colors,
while (b) higher B strongly suppresses lower A's color contribution.
Lifted kernels indicate virtual ordering only.
Squares show the color at $\mathbf{p}$; bars show normalized contributions.}
  \label{fig:height}
\end{figure}

Each kernel carries a learnable height parameter \(h_s\in\mathbb R\), from which we obtain the effective virtual height \(z_s=\sigma(h_s)\in(0,1)\).
Here, \(\sigma(t)=1/(1+e^{-t})\) is the logistic sigmoid function.
For kernels selected by their cut-modulated responses, we compute the initial weights as
\begin{equation}
    q_s^{(0)}(\mathbf p)
    =
    \widehat{\alpha}_s(\mathbf p)
    \exp\!\left[\beta(z_s-0.5)\right],
    \label{eq:height_weight}
\end{equation}
where \(\beta>0\) is a fixed coefficient that converts height differences into relative weight differences.
For equal spatial responses, two kernels separated by a height difference \(\Delta z\) have an initial weight ratio of \(\exp(\beta\Delta z)\).
Larger \(\beta\) therefore strengthens the influence of higher kernels relative to lower ones.
Spatial responses remain part of the weights, so height alone does not determine a kernel's contribution.

To create layer-like separation, we further gate each contribution using its height difference from a local reference.
The reference is the highest kernel among those with sufficient response:
\begin{equation}
\begin{aligned}
    \mathcal A(\mathbf p)
    &=
    \left\{
        s\in\mathcal K(\mathbf p):
        \widehat{\alpha}_s(\mathbf p)
        \geq
        \max\!\left(\epsilon_\alpha,\rho\alpha_{\max}(\mathbf p)\right)
    \right\},\\
    \alpha_{\max}(\mathbf p)
    &=
    \max_{j\in\mathcal K(\mathbf p)}
    \widehat{\alpha}_j(\mathbf p),\\
    z_{\mathrm{ref}}(\mathbf p)
    &=
    \max_{j\in\mathcal A(\mathbf p)}z_j.
\end{aligned}
\label{eq:height_reference}
\end{equation}
The absolute threshold \(\epsilon_\alpha\) and relative threshold \(\rho\) prevent a high kernel with negligible response from defining the reference and suppressing kernels that actually cover the query point.
We then compute
\begin{equation}
\begin{aligned}
    g_s(\mathbf p)
    &=
    \frac{
        \sigma\!\left(
            \frac{\delta-[z_{\mathrm{ref}}(\mathbf p)-z_s]}{T_h}
        \right)
    }{
        \sigma(\delta/T_h)
    },\\
    q_s(\mathbf p)
    &= q_s^{(0)}(\mathbf p)\,g_s(\mathbf p),
\end{aligned}
\label{eq:height_gate}
\end{equation}
where \(\delta\) specifies the height margin and \(T_h\) controls the softness of the transition.
Kernels close to the reference height can blend within the same virtual layer, whereas those substantially below it are strongly attenuated.
The denominator makes the gate equal to one at the reference height.
If \(\mathcal A(\mathbf p)\) is empty, we set \(g_s(\mathbf p)=1\).

Finally, we normalize the gated weights:
\begin{equation}
    \pi_s(\mathbf p)
    =
    \frac{
        q_s(\mathbf p)
    }{
        \sum_{j\in\mathcal K(\mathbf p)}q_j(\mathbf p)
    },
    \label{eq:height_normalization}
\end{equation}
and compute the surface color as
\begin{equation}
    C(\mathbf p)=
    \begin{cases}
        \displaystyle
        \sum_{s\in\mathcal K(\mathbf p)}
        \pi_s(\mathbf p)\,\mathbf c_s,
        & \text{if any kernel responds},\\[4pt]
        \mathbf c_{\mathrm{nearest}},
        & \text{otherwise},
    \end{cases}
    \label{eq:cuttex_color}
\end{equation}
where \(\mathbf c_{\mathrm{nearest}}\) is the color of the nearest kernel returned by HKTex's candidate search.
No global base color is used, and the convex blend remains within \([0,1]^3\).
Correctly colored kernels can rise above a mixed-color kernel and suppress its influence without relying on additional kernels merely to dilute that influence.
Virtual heights also complement cuts: a higher kernel aligned with one side of a boundary can dominate the overlap, reducing the need for kernels on both sides to meet precisely.

\subsection{Optimization and Compact Storage}
\label{sec:optimization}

\paragraph{Initialization.}
We initialize kernel centers and shapes following HKTex and assign colors from the training texture at their centers.
A short fitting stage establishes the initial kernel layout with cuts disabled and virtual heights held equal.
We then extract edge samples from texture color gradients and map them onto the surface.
For each kernel, a local cut line is initialized by robust fitting to nearby edge samples, weighted by kernel responses and gradient strengths.
Cuts are enabled where the samples form a coherent boundary with sufficient support and color contrast on both sides.
The height parameters start at \(h_s=0\), giving equal effective heights before joint optimization.

\paragraph{Joint optimization.}
We fit the color field to the target texture following HKTex.
For a batch of surface points \(\mathcal P\), the reconstruction loss is
\begin{equation}
    \mathcal L =
    \frac{1}{|\mathcal P|}
    \sum_{\mathbf p\in\mathcal P}
    \left\|
        C(\mathbf p)-C_{\mathrm{gt}}(\mathbf p)
    \right\|_2^2,
    \label{eq:reconstruction_loss}
\end{equation}
where \(C_{\mathrm{gt}}(\mathbf p)\) is the target texture color sampled at the same surface location.
All continuous kernel parameters are jointly optimized, with kernel centers updated along surface geodesics.
When a center crosses a triangle boundary, its cut normal is projected onto the new tangent plane, normalized, and re-expressed in the new local frame.
The parameter and optimizer-state updates are detailed in the supplementary material.

\paragraph{Boundary-aware density control.}
We retain HKTex's error ranking and growth budget, while using local color structure to distinguish boundary leakage from insufficient spatial resolution.
For each candidate kernel, texture color gradients provide proposed boundary locations and orientations.
We assess each proposal using the distribution of training colors within the kernel's support.
Colors are quantized into joint RGB bins, and sample contributions are accumulated using spatial responses before height weighting.
After normalization, the histogram gives probabilities \(p_k\), with color entropy \(H=-\sum_k p_k\log_2 p_k\).
Low entropy indicates that the sampled colors are concentrated in a few bins.

A proposed line divides the same samples into two sides.
We compute their color entropies \(H_-\) and \(H_+\) and total response weights \(M_-\) and \(M_+\).
The entropy reduction is
\begin{equation}
    \Delta H =
    H-
    \frac{M_-H_-+M_+H_+}{M_-+M_+}.
    \label{eq:partition_gain}
\end{equation}
A large reduction indicates that the line separates the mixed colors into more consistent regions.
To obtain reliable color statistics, each side must contain enough samples, avoid domination by a few high-weight points, and account for a sufficient share of the kernel's response.
If a valid proposal yields two low-entropy regions and sufficient entropy reduction, we update the cut without adding kernels.
Otherwise, a valid proposal with sufficient information gain or balance can guide a split within the growth budget.
The two children are placed in their respective regions, initialized with representative colors, and assigned cuts that retain opposite sides of the boundary.
They inherit the parent's virtual height.
Candidates that do not qualify for boundary-guided refinement use HKTex's native cloning or splitting, inheriting any existing cuts.
Cut parameters are adjusted as kernel centers and local frames change, and parameter arrays and optimizer states are synchronized after refinement.
Joint optimization and density control continue until the training budget is exhausted.

\paragraph{Compact storage.}
HKTex stores 10 values per kernel: three for its center, including the face index, four for its shape, and three for its color.
It also stores three global base-color values.
CutTex adds one virtual height per kernel and stores three geometric cut parameters only for cut-enabled kernels.
For the same total number of kernels \(N\), with \(N_{\mathrm{cut}}\) enabled cuts in CutTex, the stored-value counts are
\begin{equation}
\begin{aligned}
    P_{\mathrm{HKTex}} &= 10N+3,\\
    P_{\mathrm{CutTex}} &= 11N+3N_{\mathrm{cut}}.
\end{aligned}
\label{eq:parameter_count}
\end{equation}
We place cut-enabled kernels first and record their count, avoiding an enablement bitmap or per-cut indices.
The conversion from training parameters to geometric storage is detailed in the supplementary material.
These counts exclude file headers and shared mesh and spectral data.

\section{Experiments}
\label{sec:experiments}

\begin{figure*}[t]
    \centering
    \includegraphics[width=0.98\textwidth]{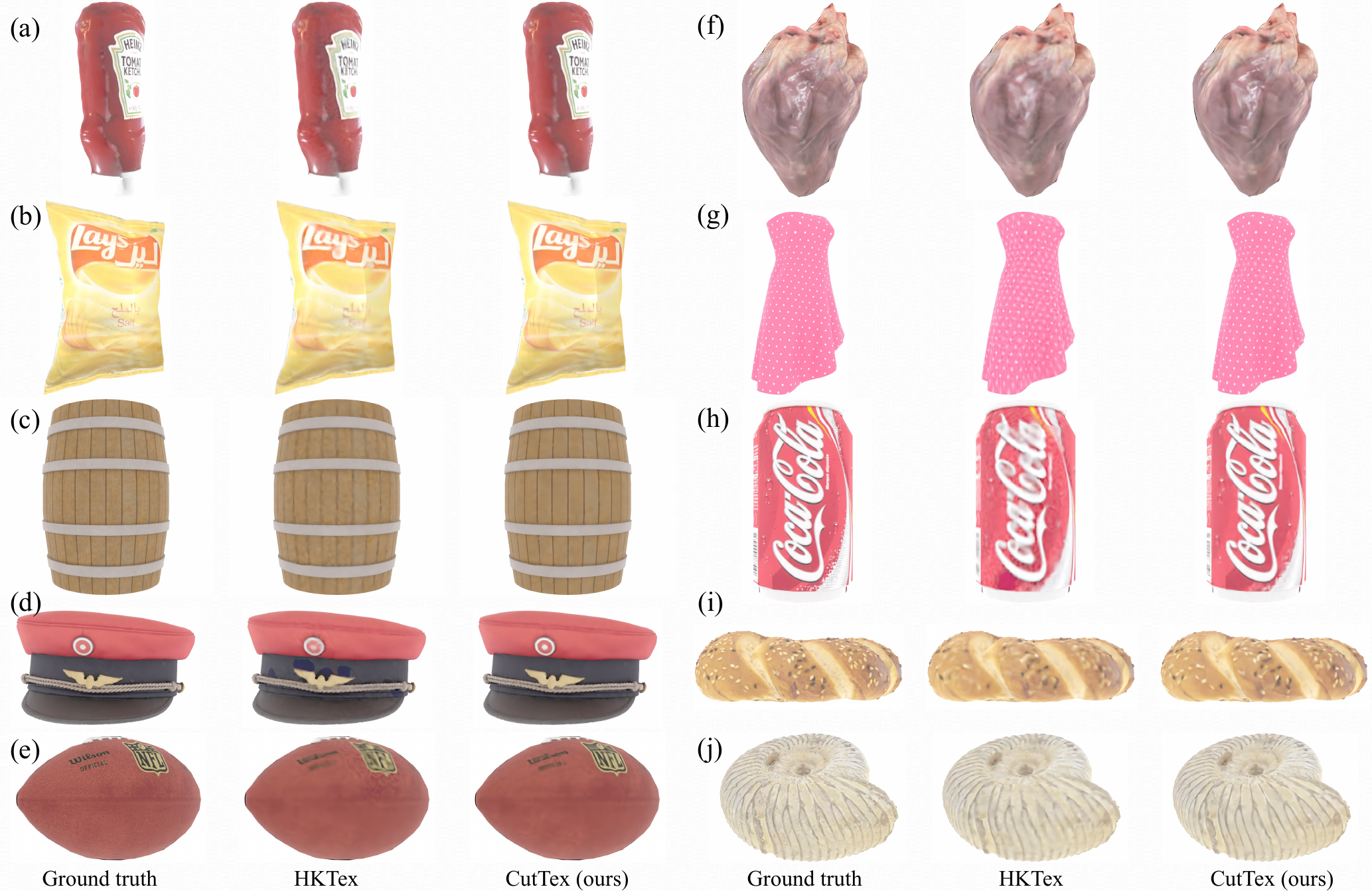}
    \caption{Qualitative comparison of texture reconstruction.}
    \label{fig:texture_reconstruction}
\end{figure*}

\subsection{Experimental Setup}
\label{sec:experimental_setup}

\paragraph{Implementation details.}
We implement CutTex in PyTorch, using FAISS~\cite{johnson2019billion} for kernel candidate search and Mitsuba 3~\cite{jakob2022mitsuba3} for rendering.
Each object is fitted independently.
The standard texture-fitting configuration initializes 1,000 kernels, allows up to 5,000, and runs for 5,000 steps, including a 400-step initial fitting stage before activating cuts and heights.
All parameters are optimized with Adam except kernel centers, which follow HKTex's geodesic position optimizer.
For height blending, we set \(\beta=8\), \(\delta=0.12\), \(T_h=0.025\), \(\epsilon_\alpha=0.01\), and \(\rho=0.05\).
Multi-view configurations, learning rates, schedules, and density-control settings are provided in the supplementary material.

\paragraph{Baselines.}
Our primary baseline is HKTex~\cite{foti2026hktex}, using its released implementation\footnote{\url{https://github.com/circle-group/hktex}}.
HKTex and CutTex share the same meshes, supervision, kernel-count limits, and optimization steps within each standard comparison.
We additionally evaluate increased-budget HKTex targeting CutTex's storage size.
Following HKTex, we also include Instant-NGP~\cite{mueller2022instant}, Intrinsic Neural Fields~\cite{koestler2022intrinsic}, and Image-GS~\cite{zhang2025imagegs} as baselines.
Together, these methods provide complementary comparisons of reconstruction quality and storage efficiency across different representation designs.

\paragraph{Datasets.}
Our primary quantitative evaluation uses TexVerse~\cite{zhang2025texverse}.
We select static textured meshes with fewer than 120,000 vertices and screen them for loading, texture decoding, closedness, connectivity, texture coverage, and spectral basis computation.
We select 320 assets for texture-fitting comparisons and 42 for multi-view fitting.
A disjoint set of 110 assets is used for texture-fitting ablations, with 30 selected for multi-view ablations.
Each multi-view group is a subset of its corresponding texture-fitting group.
Results use assets with complete outcomes for all compared methods or configurations.
Detailed filtering criteria and additional evaluations are provided in the supplementary material.

\paragraph{Evaluation metrics.}
Method comparisons use five matched \(2048\times2048\) views at four samples per pixel.
We report MSE, PSNR, SSIM, and LPIPS, averaged over views and then assets.
MSE averages squared RGB errors over foreground pixels and color channels.
Storage measures the FP32 forward representation, excluding shared mesh and spectral data.
Full metric definitions, MS-SSIM results, and the separate component-ablation protocol are provided in the supplementary material.

\begin{table}[t]
    \centering
    \caption{Texture-fitting comparisons on TexVerse. Entries report mean values. Incr.\ HKTex targets CutTex's storage size. Bold marks the best values throughout the tables; underlining marks the second-best values in this table.}
    \label{tab:texture_reconstruction}
    \footnotesize
    \setlength{\tabcolsep}{2.5pt}
    \renewcommand{\arraystretch}{1.10}
    \begin{tabular}{@{}lccccc@{}}
        \toprule
        Method & \shortstack{PSNR\\$(\mathrm{dB},\uparrow)$} & \shortstack{LPIPS\\$(\times10^{-2},\downarrow)$} & \shortstack{SSIM\\$(\%,\uparrow)$} & \shortstack{MSE\\$(\times10^{-3},\downarrow)$} & \shortstack{Storage\\$(\mathrm{KB},\downarrow)$} \\
        \midrule
        Instant-NGP & 26.62 & 29.42 & 84.28 & 4.788 & \textbf{104.95} \\
        INFs & 27.15 & 31.88 & 84.64 & 4.496 & \underline{145.91} \\
        Image-GS & 24.16 & 33.09 & 81.68  & 93.14 & 367.94 \\
        \midrule
        HKTex & 29.10 & 28.32 & 85.35 & 3.870 & 189.76 \\
        Incr.\ HKTex & \underline{29.31} & \underline{28.01} & \underline{85.50} & \underline{3.760} & 250.63 \\
        \midrule
        \textbf{CutTex (ours)} & \textbf{30.92} & \textbf{23.85} & \textbf{87.56} & \textbf{2.670} & 251.41 \\
        \bottomrule
    \end{tabular}
    \vspace{-1em}
\end{table}

\subsection{Texture Reconstruction}
\label{sec:texture_reconstruction}

\paragraph{Qualitative comparison.}
Fig.~\ref{fig:texture_reconstruction} compares CutTex with HKTex on diverse textured objects.
CutTex produces sharper color boundaries (c, d, g) and clearer high-frequency texture details (i, j).
Together, these improvements enhance text legibility, preserving letter shapes and separating them more clearly from the background (a, b, e, h).
Panel (d) also shows patch-like artifacts where HKTex fills regions without kernel responses using a global base color that mismatches the local appearance.
CutTex instead uses the nearest kernel's color for a more consistent fallback, with no such artifacts observed in our visualizations.
These advantages yield clearer surface appearance even on objects without prominent color boundaries or high-frequency patterns (f).

\paragraph{Quantitative comparison.}
Table~\ref{tab:texture_reconstruction} shows that CutTex achieves the best texture-fitting quality among the compared methods across all four reported reconstruction metrics on TexVerse.
For multi-view image fitting, Table~\ref{tab:multiview_reconstruction} shows consistent improvements over both HKTex variants, extending the benefits beyond direct texture supervision.
The additional cut and height parameters increase storage, but increasing HKTex's kernel budget to approximately match CutTex's storage does not close the texture-fitting reconstruction gap.
This comparison highlights the value of boundary control and flexible blending beyond simply allocating more kernels.
The improvements across pixel-level, perceptual, and structural metrics indicate that CutTex better preserves both local appearance and image structure.
Complete metrics and additional qualitative comparisons are provided in the supplementary material.

\begin{table}[t]
    \centering
    \caption{Multi-view fitting comparisons on TexVerse. Entries report mean values.}
    \label{tab:multiview_reconstruction}
    \footnotesize
    \setlength{\tabcolsep}{2.5pt}
    \renewcommand{\arraystretch}{1.10}
    \begin{tabular}{@{}lccccc@{}}
        \toprule
        Method & \shortstack{PSNR\\$(\mathrm{dB},\uparrow)$} & \shortstack{LPIPS\\$(\times10^{-2},\downarrow)$} & \shortstack{SSIM\\$(\%,\uparrow)$} & \shortstack{MSE\\$(\times10^{-3},\downarrow)$} & \shortstack{Storage\\$(\mathrm{KB},\downarrow)$} \\
        \midrule
        HKTex & 24.61 & 29.06 & 80.37 & 5.720 & \textbf{165.82} \\
        Incr.\ HKTex & 24.67 & 28.72 & 80.53 & 5.690 & 180.50 \\
        \midrule
        \textbf{CutTex (ours)} & \textbf{25.82} & \textbf{24.98} & \textbf{82.35} & \textbf{4.900} & 197.85 \\
        \bottomrule
    \end{tabular}
\end{table}

\begin{table}[t]
    \centering
    \caption{Progressive texture-fitting ablations on 110 TexVerse assets. Each stage adds the indicated component.}
    \label{tab:detail_ablation}
    \footnotesize
    \setlength{\tabcolsep}{2.5pt}
    \renewcommand{\arraystretch}{1.10}
    \begin{tabular}{@{}lcccc@{}}
        \toprule
        Configuration & \shortstack{MSE\\$(\times10^{-3},\downarrow)$} & \shortstack{PSNR\\$(\mathrm{dB},\uparrow)$} & \shortstack{LPIPS\\$(\times10^{-2},\downarrow)$} & \shortstack{Storage\\$(\mathrm{KB},\downarrow)$} \\
        \midrule
        HKTex & 3.6465 & 26.586 & 11.947 & \textbf{199.87} \\
        \midrule
        + bounded RGB blending & 3.8036 & 26.363 & 12.340 & 199.91 \\
        + cut lines & 2.7386 & 27.927 & 9.787 & 244.37 \\
        + virtual heights & 2.6526 & 28.140 & 9.560 & 264.40 \\
        \midrule
        \shortstack[l]{+ relative-height gate\\\textbf{CutTex (ours)}} & \textbf{2.6044} & \textbf{28.226} & \textbf{9.186} & 264.43 \\
        \bottomrule
    \end{tabular}
    \vspace{-1em}
\end{table}

\subsection{Ablation Studies and Analysis}
\label{sec:ablation_analysis}

\paragraph{Component ablations.}
Starting from HKTex, we progressively add bounded RGB blending, cut lines with boundary-guided refinement, virtual-height weighting, and relative-height gating.
All stages share the initialization, 400-step warm-up, training batches, optimization steps, and kernel-count limit.
Table~\ref{tab:detail_ablation} shows that bounded RGB blending alone slightly degrades quality, while subsequent additions improve reconstruction, with the complete CutTex model achieving the best results.

\begin{figure}[t]
  \centering
  \setlength{\fboxsep}{4pt}
  \includegraphics[width=0.98\columnwidth]{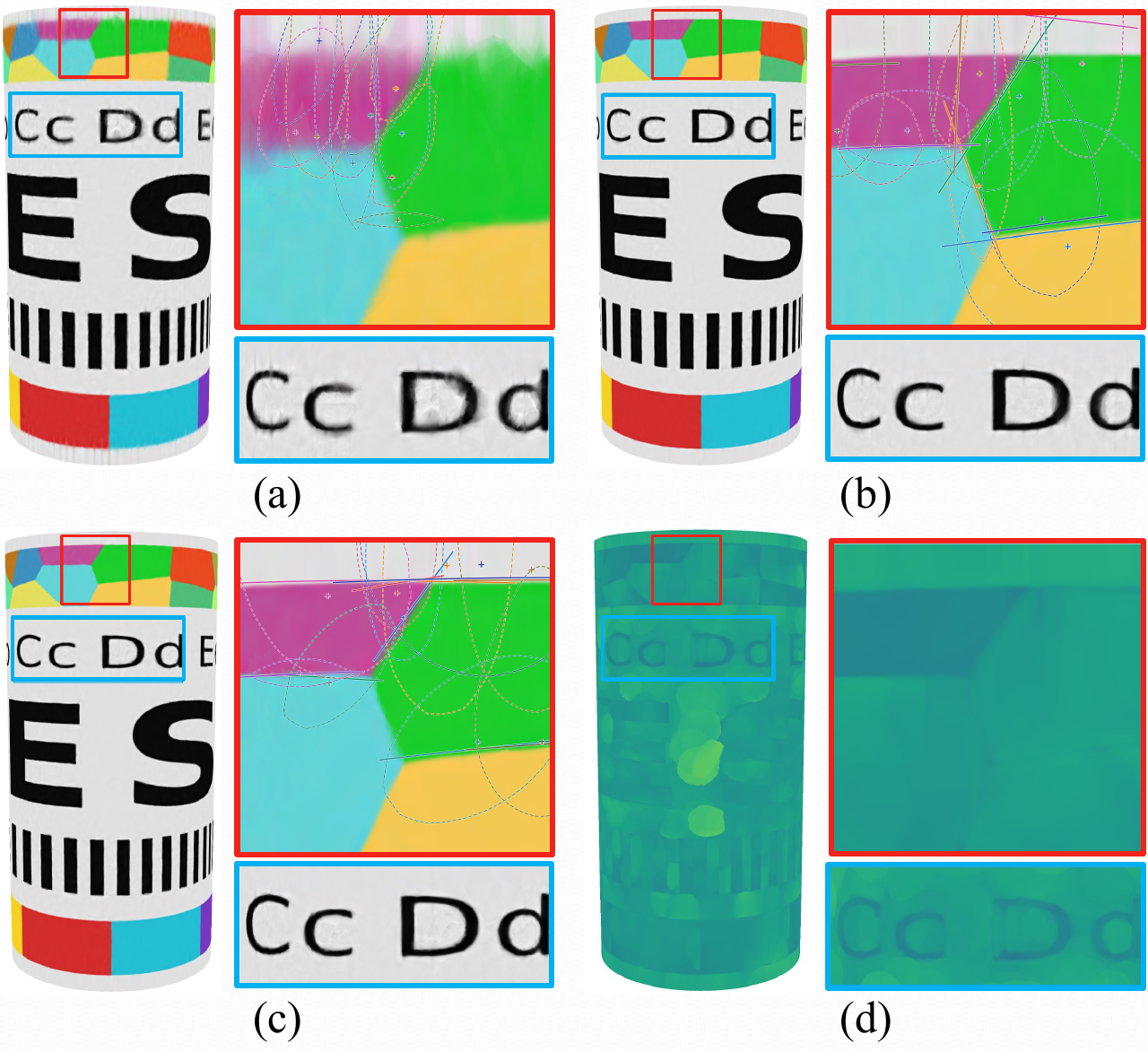}
    \caption{Ablation study. Progressive additions to HKTex: (a) bounded RGB blending, (b) cut lines, and (c) virtual heights. (d) Virtual-height visualization, with lighter colors indicating higher virtual heights.}
  \label{fig:ablation}
\end{figure}

\paragraph{Boundary and blending analysis.}
Figs.~\ref{fig:intro} and~\ref{fig:ablation} show the same cylindrical example, enabling direct comparison between HKTex, the intermediate configurations, and the complete method.
Fig.~\ref{fig:intro}(a) provides the ground truth, while Fig.~\ref{fig:intro}(b) shows HKTex's boundary-crossing and overlapping kernels.
Their color leakage blurs the boundaries, and compensatory residual updates can spread errors into neighboring regions.
The blue inset also shows white saturation artifacts from out-of-range RGB values.
With bounded RGB blending (Fig.~\ref{fig:ablation}(a)), these white artifacts disappear and blur is concentrated near the boundaries, although many kernels still cross them.
Adding cut lines (b) substantially sharpens the color transitions by trimming kernel influence on the opposite side.

Virtual heights (c) further improve boundary definition and text legibility by allowing higher kernels to suppress unwanted contributions from lower ones.
This reduces dependence on precisely matching the footprints of kernels on both sides of a boundary.
Fig.~\ref{fig:ablation}(d) visualizes the contribution-weighted mean virtual height at each point, with lighter colors indicating higher values.
Height differences emerge across color boundaries; the narrow dark letters also exhibit lower values than the surrounding background.
This layer-like organization allows background kernels to dominate near letter boundaries while lower kernels supply the dark interiors, helping preserve sharp text contours.
The complete result in Fig.~\ref{fig:intro}(c) combines these effects with relative-height gating, whose additional benefit is reported in Table~\ref{tab:detail_ablation}.

\section{Conclusion}
\label{sec:conclusion}

We presented CutTex, an extension of HKTex for representing high-frequency textures and sharp color boundaries on meshes.
Learnable cut lines align kernel footprints with local color boundaries, while bounded RGB colors and virtual heights provide layer-like control over overlapping contributions.
Together with the adapted optimization strategy, these designs better preserve fine details and high-contrast boundaries, with reconstruction gains extending to general textured objects.
Our results highlight the value of jointly controlling kernel boundaries and color blending within an intrinsic surface texture representation.

\clearpage
\maketitlesupplementary
\setcounter{section}{0}
\setcounter{equation}{0}
\setcounter{figure}{0}
\setcounter{table}{0}
\renewcommand{\thesection}{S\arabic{section}}
\renewcommand{\theequation}{S\arabic{equation}}
\renewcommand{\thefigure}{S\arabic{figure}}
\renewcommand{\thetable}{S\arabic{table}}
\providecommand{\suppdraft}[1]{\par\smallskip\noindent\textcolor{gray}{\textit{Draft note: #1}}\par\smallskip}

This supplementary material provides additional implementation details and analysis of CutTex.
Sec.~\ref{supp:implementation} describes the fitting protocol, cut-scale and frame updates, geometric filtering, and density control.
Sec.~\ref{supp:storage} explains geometric storage and optional cut revocation.
Sec.~\ref{supp:discussion} analyzes source-mass normalization, output clamping, and degenerate tangent frames.
Sec.~\ref{supp:additional_experiments} presents dataset construction, quantitative comparisons, component ablations, and additional reconstruction analyses.
Sec.~\ref{supp:material_attributes} discusses encoding PBR attributes with shared kernels.
Sec.~\ref{supp:limitations} summarizes the remaining limitations, and Sec.~\ref{supp:code} introduces the supplementary code and reproduction commands.

\section{Additional Implementation Details}
\label{supp:implementation}

We follow the main paper's notation: \(\mathbf p_s^\star\) is the source position, \(\alpha_s(\mathbf p)\) is the filtered HKTex response before cutting, and \(\boldsymbol{\ell}_s=(\phi_s,d_s,\zeta_s)\) contains the cut normal angle, normalized signed offset, and log-sharpness.
The virtual-height parameter \(h_s\) is distinct from all cut parameters.

\subsection{Fitting Protocol and Hyperparameters}
\label{supp:fitting_protocol}

Each asset is fitted independently to its target appearance.
For texture fitting, kernel centers and shapes are initialized following HKTex~\cite{foti2026hktex}, and colors are initialized from the source texture at the kernel centers.
An initial fitting stage uses RGB blending with cuts disabled 
and all effective heights equal.
We then initialize cuts from texture edges and jointly optimize 
the augmented representation.

The training objective minimizes squared RGB errors against BaseColor samples drawn on the mesh surface.
The training loss averages the sum of squared RGB errors over surface samples, whereas evaluation MSE averages over both samples and color channels.

Unless otherwise specified, texture fitting uses a response power of \(P=1\) and 4,096 surface samples per optimization step.
We initialize 1,000 kernels and allow adaptive density control to increase their number up to 5,000.
Optimization runs for 5,000 steps, including the initial 400-step fitting stage.

Scalar attributes and cut parameters are optimized with Adam, while kernel positions use HKTex's surface-constrained optimizer.
Table~\ref{supp:tab:settings} lists the cut and height settings.
The auxiliary scale is updated without gradient propagation, and cut sharpness is constrained through its log parameter.

\begin{table}[t]
    \centering
    \caption{Cut and height settings for the standard 
    fitting configuration.}
    \label{supp:tab:settings}
    \small
    \setlength{\tabcolsep}{4pt}
    \begin{tabular}{@{}lc@{}}
        \toprule
        Setting & Value \\
        \midrule
        Candidate / blending kernels & 50 / 30 \\
        Learning rate for \(\phi_s,d_s,\zeta_s\) 
            & 0.002 / 0.001 / 0.002 \\
        Learning rate for \(h_s\) & 0.002 \\
        Initial effective cut sharpness & 16 \\
        Cut sharpness range & \([1,128]\) \\
        Added-parameter StepLR interval / factor 
            & 1,000 / 0.5 \\
        Height coefficient \(\beta\) & 8 \\
        Height margin \(\delta\) / temperature \(T_h\) 
            & 0.12 / 0.025 \\
        Reference thresholds \(\epsilon_\alpha,\rho\) 
            & 0.01 / 0.05 \\
        Back-face temperature \(T_n\) & 0.1 \\
        Scale decay / update interval & 0.98 / 50 \\
        Scale minimum accumulated response / length 
            & 1 / 0.002 \\
        \bottomrule
    \end{tabular}
\end{table}

\subsection{Auxiliary Scale Estimation and Updates}
\label{supp:scale_updates}

\paragraph{Scale interpretation.}
The positive length \(R_s\) provides a local unit for the cut, rather than an additional learnable shape parameter.
The HKTex threshold \(\tau_s\) changes the spatial response of the underlying kernel, while \(R_s\) estimates the extent of that response.
Other shape parameters, surface geometry, and the sampling distribution also affect the estimate.
Thus, \(R_s\) is neither a hard support radius nor a geodesic radius.

\paragraph{Response-weighted distances.}
Training points are sampled on the mesh and shared among kernels.
For each point, HKTex retrieves candidate kernels and evaluates their responses.
For kernel \(s\), let \(\mathcal B_s\) contain the sampled points for which it is a candidate.
For nonzero total response, its response-weighted RMS distance is
\begin{equation}
    R_s^{\mathrm{est}}=
    \sqrt{
        \frac{
            \sum_{\mathbf p\in\mathcal B_s}
            \alpha_s(\mathbf p)\,
            \|\mathbf p-\mathbf p_s^\star\|_2^2
        }{
            \sum_{\mathbf p\in\mathcal B_s}\alpha_s(\mathbf p)
        }
    }.
    \label{supp:eq:rms_scale}
\end{equation}
The denominator is the total response, so strongly influenced points contribute more than weak-response tail points.
Distances are Euclidean distances between surface points.
The same response-weighted estimate initializes the auxiliary scale when cuts are introduced.

\paragraph{Moving accumulation.}
We update the scale using statistics accumulated from training batches.
For the current batch, define
\begin{equation}
\begin{aligned}
    A_s &= \sum_{\mathbf p\in\mathcal B_s}\alpha_s(\mathbf p),\\
    B_s &= \sum_{\mathbf p\in\mathcal B_s}
    \alpha_s(\mathbf p)\|\mathbf p-\mathbf p_s^\star\|_2^2.
\end{aligned}
\label{supp:eq:scale_batch}
\end{equation}
Starting from \(M_s=Q_s=0\), the running response mass and second moment are updated as
\begin{equation}
    M_s\leftarrow\rho_R M_s+A_s,
    \qquad Q_s\leftarrow\rho_R Q_s+B_s,
    \label{supp:eq:scale_accumulation}
\end{equation}
with \(\rho_R=0.98\).
Every 50 steps, kernels with \(M_s\geq1\) receive the estimate
\begin{equation}
    R_s'=\max\!\left(\sqrt{Q_s/M_s},R_{\min}\right),
    \qquad R_{\min}=0.002.
    \label{supp:eq:scale_estimate}
\end{equation}
The remaining kernels retain their previous scales.
Evaluation queries do not update these accumulators.
The batch increments in Eq.~\eqref{supp:eq:scale_accumulation} are not multiplied by \(1-\rho_R\); this convention affects the accumulated-response threshold, although a common scaling cancels in \(Q_s/M_s\).

The statistics use responses before the cut, back-face gate, and height weighting, so the estimate describes the underlying footprint rather than the retained part alone.
It combines historical batches and follows the training sampler, rather than computing an exact integral of the current footprint.

\paragraph{Coupled parameter updates.}
Changing \(R_s\) alone would move the cut and change its transition width.
When refreshing the scale, we therefore set
\begin{equation}
\begin{aligned}
    \chi_s &= R_s/R_s',\\
    d_s' &= \chi_s d_s,\\
    \zeta_s' &= \zeta_s-\log\chi_s.
\end{aligned}
\label{supp:eq:scale_reparameterization}
\end{equation}
These updates preserve the physical signed offset and spatial sharpness:
\begin{equation}
    d_s'R_s'=d_sR_s,
    \qquad
    \frac{e^{\zeta_s'}}{R_s'}=
    \frac{e^{\zeta_s}}{R_s}.
    \label{supp:eq:scale_invariants}
\end{equation}
Consequently, the cut logit remains unchanged:
\begin{equation}
    e^{\zeta_s'}\!\left(d_s'-\frac{t_s}{R_s'}\right)
    =
    e^{\zeta_s}\!\left(d_s-\frac{t_s}{R_s}\right),
    \label{supp:eq:scale_logit_invariance}
\end{equation}
where \(t_s=\mathbf n_s^\top(\mathbf p-\mathbf p_s^\star)\).
This reparameterization does not change the angle, source position, colors, height, or underlying heat-kernel parameters.
The implementation subsequently constrains \(e^{\zeta_s'}\) to \([1,128]\); the equality holds before this constraint and remains exact when it does not activate.

The first and second Adam moments of \(d_s\) are multiplied by \(\chi_s\) and \(\chi_s^2\), respectively, while those of \(\zeta_s\) and \(\phi_s\) are retained.
This is an implementation-level moment adjustment; Eq.~\eqref{supp:eq:scale_logit_invariance} establishes forward invariance, not invariance of subsequent Adam trajectories.

\subsection{Cut Parameter Updates Across Faces}
\label{supp:face_transfer}

The cut angle is expressed in an orthonormal frame of the source triangle.
The first axis \(\mathbf e_{1,s}\) follows the triangle's first edge, and the second is \(\mathbf e_{2,s}=\mathbf N_s\times\mathbf e_{1,s}\), where \(\mathbf N_s\) is the unit face normal.
When the source enters another triangle, retaining the same angle would make the cut rotate with the new reference frame.
We instead re-express its direction through a projection-based transfer.

Let superscripts \(o\) and \(n\) denote the old and new source frames.
We reconstruct the old unit cut normal and project it onto the new tangent plane:
\begin{equation}
\begin{aligned}
    \mathbf n_s^o
    &=\cos\phi_s\,\mathbf e_{1,s}^o
      +\sin\phi_s\,\mathbf e_{2,s}^o,\\
    \mathbf t_s
    &=\mathbf n_s^o-
    \bigl((\mathbf n_s^o)^\top\mathbf N_s^n\bigr)\mathbf N_s^n.
\end{aligned}
\label{supp:eq:normal_projection}
\end{equation}
For \(\|\mathbf t_s\|\geq10^{-8}\), we set
\(\mathbf n_s^n=\mathbf t_s/\|\mathbf t_s\|\); otherwise, we use \(\mathbf e_{1,s}^n\).
The new angle is
\begin{equation}
    \phi_s^n=\operatorname{atan2}\!\left(
        (\mathbf n_s^n)^\top\mathbf e_{2,s}^n,
        (\mathbf n_s^n)^\top\mathbf e_{1,s}^n
    \right).
    \label{supp:eq:angle_transfer}
\end{equation}
Angles are interpreted modulo \(2\pi\).
The reference-face index is updated together with the angle.

Ordinary face changes do not separately rescale \(d_s\), \(\zeta_s\), or \(R_s\).
The cut retains its offset and sharpness relative to the moving source, rather than preserving a fixed plane in world coordinates.
The angle's Adam moments are retained.
Between faces with different normals, projection and normalization are not an isometric parallel transport and need not preserve the mask at fixed world points.

Cut initialization and refinement events are handled separately.
When an event replaces the cut direction, we recompute its angle in the current source frame and clear the corresponding angle gradient and first and second Adam moments.

\subsection{Back-Face Response Filtering}
\label{supp:backface}

\paragraph{Geometric motivation.}
The cut transition is centered on the plane
\(\mathbf n_s^\top(\mathbf p-\mathbf p_s^\star)=d_sR_s\).
Its intersection with a folded surface can contain multiple curves or disconnected segments.
The cut mask evaluates the plane-side condition at each query point; it does not identify which intersection belongs to the source's local surface region.

This ambiguity is particularly relevant to thin structures.
Since the cut normal \(\mathbf n_s\) lies in the source tangent plane, it is orthogonal to the source surface normal \(\mathbf N_s\).
A displacement approximately parallel to \(\mathbf N_s\) therefore has little projection onto \(\mathbf n_s\).
The cut may retain contributions on the reverse side whenever the underlying heat response there is nonzero.

\paragraph{Normal-based gate.}
We attenuate responses on oppositely oriented regions using
\begin{equation}
    g_s^{\mathrm{bf}}(\mathbf p)=
    \sigma\!\left(
        \frac{\mathbf N(\mathbf p)^\top\mathbf N_s}{T_n}
    \right),
    \qquad T_n=0.1,
    \label{supp:eq:backface_gate}
\end{equation}
where \(\mathbf N(\mathbf p)\) and \(\mathbf N_s\) are the unit face normals of the query and source triangles.
They are not interpolated vertex normals.
The gate is approximately 0.99995 for aligned normals, 0.5 for orthogonal normals, and \(4.54\times10^{-5}\) for opposite normals.

The gate applies only to kernels with enabled cuts:
\begin{equation}
    \widehat\alpha_s(\mathbf p)=
    \begin{cases}
        \alpha_s(\mathbf p)m_s(\mathbf p)g_s^{\mathrm{bf}}(\mathbf p),
        & \text{cut enabled},\\
        \alpha_s(\mathbf p),
        & \text{otherwise}.
    \end{cases}
    \label{supp:eq:complete_response}
\end{equation}
Throughout this supplement, \(\widehat\alpha_s\) denotes this combined response.
It is used before top-\(K_c\) selection and virtual-height blending, so the gate can affect both kernel selection and mixture weights.

\paragraph{Scope and implementation.}
The same filtering is used during training and inference, with no additional learned or per-kernel stored parameters.
Disabling a cut also disables its back-face gate, while retaining the kernel, color, and virtual height.

\subsection{Edge Initialization and Density Control}
\label{supp:density_control}

\paragraph{Initial edge fitting.}
For texture fitting, we compute Sobel gradients in the target RGB texture and select the strongest channel gradient at each texel.
Non-maximum suppression localizes the edge samples, which are mapped to the mesh through the source UV coordinates and triangle-local barycentric interpolation.

For each kernel, nearby surface edge samples are projected into its local tangent plane and fitted with a line using robust weighted total least squares.
Weights combine kernel responses and edge strengths, emphasizing boundaries within the kernel's effective footprint.
We initialize a cut when the samples support an approximately linear boundary with sufficient kernel response and distinct mean colors on both sides.
The initial cut retains the side containing the kernel center, and its parameters are subsequently refined through joint optimization.

\paragraph{Color statistics.}
Density-control parents are selected by HKTex's accumulated-error ranking within its growth budget.
We quantize each training RGB channel into four bins, obtaining 64 joint color bins.
For sample colors \(\mathbf y_j\) and non-negative weights \(w_j\) with positive total weight, define
\begin{equation}
\begin{aligned}
    p_k&=
    \frac{
        \sum_j w_j\,\mathbf 1[\operatorname{bin}(\mathbf y_j)=k]
    }{
        \sum_j w_j
    },\\
    H(w)&=-\sum_{k=1}^{64}p_k\log_2p_k.
\end{aligned}
\label{supp:eq:weighted_color_entropy}
\end{equation}
Zero-probability terms contribute zero, and entropy is measured in bits.

For kernel-level eligibility, probe weights use spatial responses divided by the total candidate response, with the latter bounded below by one.
For scoring a proposed line within a kernel, weights are the kernel's unnormalized combined responses \(\widehat\alpha_s\).
Neither statistic uses virtual-height weighting.
This preserves information about color heterogeneity even when a kernel's final contribution is suppressed by height competition.

\paragraph{Boundary proposals.}
We collect local probes with non-negligible kernel responses and propose candidate lines from strong response-weighted texture gradients.
Each line partitions the probes into two sides, with response sums \(M_-\), \(M_+\) and weighted color entropies \(H_-\), \(H_+\).
The local entropy reduction is
\begin{equation}
    G=H(w)-\frac{M_-H_-+M_+H_+}{M_-+M_+}.
    \label{supp:eq:entropy_gain}
\end{equation}
A larger gain indicates that the line separates the local appearance into more homogeneous regions.

We assess partition balance using
\(b_{\mathrm{bal}}=\min(M_-,M_+)/(M_-+M_+)\)
and measure effective sample support on each side by
\begin{equation}
    \operatorname{ESS}_\pm=
    \frac{\left(\sum_{j\in\mathcal B_\pm}w_j\right)^2}
    {\sum_{j\in\mathcal B_\pm}w_j^2}.
    \label{supp:eq:effective_sample_size}
\end{equation}
ESS distinguishes broadly supported statistics from those dominated by a few probes.
We reject partitions with insufficient samples, low ESS, or strongly unbalanced responses.
Among valid proposals, we select the line maximizing
\(G+\lambda_{\mathrm{bal}}b_{\mathrm{bal}}\),
where \(\lambda_{\mathrm{bal}}\) controls the preference for balanced partitions.

\paragraph{Cut, split, or native refinement.}
We generate boundary proposals for kernels with heterogeneous local colors.
When the selected proposal produces sufficiently homogeneous sides and a clear entropy reduction, we enable or update the cut without adding a kernel.
Otherwise, a valid proposal with sufficient entropy reduction or partition balance can guide a split, subject to growth-budget and generation-depth limits.
The children are placed at representative surface samples on the two sides, receive the corresponding sample colors, inherit the parent's height, and use oppositely oriented cuts.

When neither boundary-aware operation is accepted, we use HKTex's native clone or split.
Native children inherit the parent's cut state and height, so refinement of a cut-free parent does not automatically introduce cuts.

After pruning or splitting, parameter arrays, face indices, auxiliary buffers, and optimizer states are updated consistently.
New children start with zeroed optimizer moments, and cut replacement clears the affected cut-parameter moments.
Unaffected kernels retain their optimizer states.

\subsection{Height Weights and Uncovered Regions}
\label{supp:height_fallback}

For equal spatial responses, the relative weight of a kernel lying \(\Delta z\geq0\) below a qualified reference is
\begin{equation}
    W(\Delta z)=e^{-\beta\Delta z}
    \frac{\sigma((\delta-\Delta z)/T_h)}{\sigma(\delta/T_h)}.
    \label{supp:eq:relative_height_weight}
\end{equation}
The exponential term continuously favors higher kernels, while the gate strengthens attenuation at larger height gaps.
Reference eligibility determines who can set the reference height without excluding other selected kernels from blending.

The selected kernels are blended using normalized non-negative weights, with a small denominator bound for numerical stability.
When normalization yields negligible total contribution, we instead use the color of the first kernel returned by HKTex's spectral-embedding candidate search.
No global base color is added.

\subsection{Multi-View Fitting Details}
\label{supp:multiview_protocol}

For multi-view fitting, we follow the differentiable ray-based fitting pipeline of HKTex~\cite{foti2026hktex}.
Given the mesh, cameras, and illumination settings, the renderer evaluates the material field at ray intersections and computes the corresponding image colors.
The reconstruction objective minimizes the RGB L1 error after radiance clipping and the log-gamma transformation.
Gradients are backpropagated through the renderer to the kernel parameters.

Unless otherwise specified, multi-view fitting uses a response power of \(P=1\), with 1,024 training rays per optimization step.
We initialize 5,000 kernels and allow adaptive density control to increase their number up to 10,000.
Optimization runs for 3,840 steps in total.

\section{Compact Storage}
\label{supp:storage}

\subsection{Geometric Cut Representation}
\label{supp:geometric_storage}

Training uses a normalized offset and sharpness relative to \(R_s\).
For inference, we store the normal angle, physical signed offset, and spatial log-sharpness:
\begin{equation}
\begin{aligned}
    \bar d_s&=d_sR_s,\\
    \bar\zeta_s&=\zeta_s-\log R_s,\\
    \boldsymbol{\ell}_s^{\mathrm{store}}
    &=(\phi_s,\bar d_s,\bar\zeta_s).
\end{aligned}
\label{supp:eq:geometric_storage}
\end{equation}
The inference mask is
\begin{equation}
    m_s(\mathbf p)=\sigma\!\left[
        e^{\bar\zeta_s}
        \left(
            \bar d_s-\mathbf n_s^\top(\mathbf p-\mathbf p_s^\star)
        \right)
    \right].
    \label{supp:eq:geometric_mask}
\end{equation}
Since \(e^{\bar\zeta_s}=e^{\zeta_s}/R_s\) and
\(e^{\bar\zeta_s}\bar d_s=e^{\zeta_s}d_s\), this gives the same logit as the training expression.
Neither the original \(R_s\) nor a newly estimated scale is required for inference.
The quantities in Eq.~\eqref{supp:eq:geometric_storage} are also unchanged by the scale reparameterization in Eq.~\eqref{supp:eq:scale_reparameterization}, unless a sharpness constraint activates.

The angle is interpreted in the source-face frame, and signed distances use the model mesh coordinate system.
Negative offsets are retained.
The decoder can reuse the training-style forward by setting its runtime scale to one and assigning \(d_s=\bar d_s\), \(\zeta_s=\bar\zeta_s\).
Spatial sharpness must not be clipped to the training range of dimensionless sharpness during loading.

\subsection{Parameter and File Accounting}
\label{supp:storage_accounting}

Table~\ref{supp:tab:parameter_counts} lists the floating-point attributes and integer face indices required by the RGB 
representation.
For \(N\) kernels and \(N_{\mathrm{cut}}\) enabled cuts, CutTex stores \(10N+3N_{\mathrm{cut}}\) floating-point values 
and \(N\) face indices.
Counting each face index as one stored value gives a total of \(11N+3N_{\mathrm{cut}}\).
HKTex stores \(9N+3\) floating-point values and \(N\) face indices, including its global base color.

\begin{table}[t]
    \centering
    \caption{Per-kernel storage entries for the RGB 
    representation. Only cut-enabled kernels store the 
    additional cut triple. Auxiliary scales are absorbed 
    into the geometric cut parameters.}
    \label{supp:tab:parameter_counts}
    \small
    \setlength{\tabcolsep}{4pt}
    \begin{tabular}{@{}lcc@{}}
        \toprule
        Attribute & HKTex & CutTex \\
        \midrule
        Barycentric coordinates & 2 & 2 \\
        Face index & 1 & 1 \\
        Original shape parameters & 4 & 4 \\
        RGB / residual color & 3 & 3 \\
        Virtual height & 0 & 1 \\
        Enabled cut & 0 & 3 \\
        Global base color & 3 total & 0 \\
        \bottomrule
    \end{tabular}
\end{table}

We place cut-enabled kernels first and record their number, eliminating per-kernel enablement flags and per-cut indices.
The file also records the total kernel count and response power.
Auxiliary scales are absorbed into the geometric cut parameters, while controller buffers and optimizer states are omitted.

We report the storage of the forward representation with floating-point attributes stored in FP32.
The reported storage excludes the shared mesh geometry, precomputed spectral data, and training-only states.
We distinguish the stored-value counts above from the measured storage sizes, which also depend on the numerical precision and encoding of the stored attributes.


\subsection{Optional Cut Revocation}
\label{supp:cut_revocation}

As an optional compression step, we revoke unnecessary cuts under a reconstruction-error budget.
Disabling a cut removes its mask and back-face gate while retaining the kernel, color, and height.

For a probe point \(\mathbf p\), we measure the change in RGB error:
\begin{equation}
\begin{aligned}
    E(C,\mathbf y)&=\tfrac{1}{3}\|C-\mathbf y\|_2^2,\\
    \Delta E_s(\mathbf p)
    &=E(C_{-s}(\mathbf p),\mathbf y(\mathbf p))
      -E(C(\mathbf p),\mathbf y(\mathbf p)).
\end{aligned}
\label{supp:eq:cut_effect}
\end{equation}
Here, \(C_{-s}\) denotes the output with only cut \(s\) disabled.
With candidate kernels fixed, we recompute top-\(K_c\) selection and the complete color mixture.

On probe set A, each cut receives the score
\begin{equation}
    U_s^A=
    \sum_{\mathbf p\in A}\Delta E_s(\mathbf p)
    +\lambda_{\mathrm{risk}}
    \sqrt{\sum_{\mathbf p\in A}\Delta E_s(\mathbf p)^2},
    \label{supp:eq:cut_risk_score}
\end{equation}
where the second term penalizes large pointwise changes.
Cuts are ranked by increasing score.
We select a prefix \(\mathcal S_{\mathrm{rev}}\) satisfying
\begin{equation}
    \sum_{s\in\mathcal S_{\mathrm{rev}}}U_s^A
    \leq
    \epsilon_{\mathrm{pr}}\mathcal L_A,
    \qquad
    \mathcal L_A=
    \sum_{\mathbf p\in A}E(C(\mathbf p),\mathbf y(\mathbf p)).
    \label{supp:eq:revocation_budget}
\end{equation}
The proposed cuts are then disabled together on a separate probe set B.
Their combined reconstruction loss must not exceed
\((1+\epsilon_{\mathrm{pr}})\mathcal L_B\), where \(\mathcal L_B\) is the original model's loss on B.
If the budget is exceeded, the removal set is reduced and checked again.
The procedure can be applied after fitting or during training.

\section{Discussion}
\label{supp:discussion}

We discuss source-mass cancellation under heat-kernel self-normalization, gradient truncation caused by output clamping, and degenerate tangent frames in spectral precomputation.
These analyses clarify the relationship between the mathematical formulation, numerical implementation, and reconstruction behavior.

\subsection{Source-Mass Cancellation in Heat-Kernel Normalization}
\label{supp:source_mass}

\paragraph{Two roles of mass.}
HKTex~\cite{foti2026hktex} constructs its spectral representation from a mesh stiffness matrix \(\mathbf L_s\) and a mesh mass matrix \(\mathbf M_{\mathrm{mesh}}\):
\begin{equation}
    \mathbf L_s\boldsymbol{\varphi}_{s,e}
    =
    \lambda_{s,e}\mathbf M_{\mathrm{mesh}}
    \boldsymbol{\varphi}_{s,e}.
    \label{supp:eq:mesh_eigenproblem}
\end{equation}
The mesh mass matrix defines the discrete integration weights and affects the resulting spectral representation.
A separate mass factor enters when a source impulse is projected into this representation.
The cancellation below concerns this explicit source factor, rather than the mesh mass matrix in Eq.~\eqref{supp:eq:mesh_eigenproblem}.

\paragraph{How source mass enters diffusion.}
Consider query points \(\mathbf p_1,\ldots,\mathbf p_Q\), with source \(\mathbf p_s^\star\) appended as the final sample.
Let \(\mathbf\Psi_s\in\mathbb R^{(Q+1)\times E}\) contain the interpolated spectral-function values at these positions, and let \(\mathbf\Lambda_s\) be the diagonal matrix of corresponding spectral values.
The sampled quadrature matrix is
\begin{equation}
    \mathbf M_{\mathrm{samp},s}
    =
    \operatorname{diag}
    (\mu_{s,1},\ldots,\mu_{s,Q},\mu_s),
    \label{supp:eq:sample_mass}
\end{equation}
where \(\mu_s>0\) is the quadrature mass assigned to the source.
The implementation uses a unit-valued impulse,
\begin{equation}
    \boldsymbol{\delta}_s=(0,\ldots,0,1)^\top,
    \qquad
    \mathbf M_{\mathrm{samp},s}\boldsymbol{\delta}_s
    =
    \mu_s\boldsymbol{\delta}_s.
    \label{supp:eq:source_impulse_mass}
\end{equation}
This unit-valued impulse differs from a unit-integral discrete impulse, whose value would already include inverse-mass normalization.

Let \(\boldsymbol{\psi}_s(\mathbf p)\) denote the vector of spectral-function values at \(\mathbf p\).
The initial spectral coefficients are
\begin{equation}
    \mathbf\Psi_s^\top
    \mathbf M_{\mathrm{samp},s}\boldsymbol{\delta}_s
    =
    \underbrace{\mu_s}_{\text{source mass}}
    \boldsymbol{\psi}_s(\mathbf p_s^\star).
    \label{supp:eq:source_projection}
\end{equation}
Only the source mass contributes directly to this projection: the impulse is zero at every query sample.

With post-diffusion distance weights collected in \(\mathbf W_s\), the diffused signal is
\begin{equation}
    \mathbf u_s
    =
    \mathbf W_s\mathbf\Psi_s
    e^{-t\mathbf\Lambda_s}
    \mathbf\Psi_s^\top
    \mathbf M_{\mathrm{samp},s}\boldsymbol{\delta}_s.
    \label{supp:eq:sampled_heat_diffusion}
\end{equation}
Define the spectral response before multiplication by source mass as
\begin{equation}
\begin{aligned}
    K_s(\mathbf p)
    &=
    \boldsymbol{\psi}_s(\mathbf p)^\top
    e^{-t\mathbf\Lambda_s}
    \boldsymbol{\psi}_s(\mathbf p_s^\star)\\
    &=
    \sum_{e=1}^{E}
    e^{-t\lambda_{s,e}}
    \varphi_{s,e}(\mathbf p)
    \varphi_{s,e}(\mathbf p_s^\star).
\end{aligned}
\label{supp:eq:mass_free_heat}
\end{equation}
Writing \(K_s^\star=K_s(\mathbf p_s^\star)\) and using the source distance weight \(w_s(\mathbf p_s^\star)=1\), we obtain
\begin{equation}
\begin{aligned}
    u_s(\mathbf p)&=\mu_s w_s(\mathbf p)K_s(\mathbf p),\\
    u_s(\mathbf p_s^\star)&=\mu_s K_s^\star.
\end{aligned}
\label{supp:eq:mass_weighted_response}
\end{equation}

\paragraph{Cancellation by source-response normalization.}
HKTex divides each query response by the response at the same source.
For \(K_s^\star>0\), the shared source factor cancels:
\begin{equation}
\begin{aligned}
    \widetilde h_s^{\,0}(\mathbf p)
    &=
    \frac{u_s(\mathbf p)}{u_s(\mathbf p_s^\star)}\\
    &=
    \frac{
        \underbrace{\mu_s}_{\text{source mass}}\,
        w_s(\mathbf p)K_s(\mathbf p)
    }{
        \underbrace{\mu_s}_{\text{same source mass}}\,
        K_s^\star
    }\\
    &=
    \underbrace{\frac{\mu_s}{\mu_s}}_{=1}
    \frac{w_s(\mathbf p)K_s(\mathbf p)}{K_s^\star}.
\end{aligned}
\label{supp:eq:source_mass_cancellation}
\end{equation}
Thus, for fixed spectral data and other kernel attributes, the explicit source mass does not affect the ideally normalized response.
This is an algebraic cancellation, rather than an effect that requires compensation by other learned parameters.

The cancellation holds for interpolated, density-estimated, or constant source masses.
It also holds for finite or interpolated spectral representations, provided the numerator and denominator use the same source factor, spectral data, and diffusion time.
Consequently, subsequent response powers, soft-step filtering, top-k selection, and color composition cannot reintroduce this factor when they depend only on the normalized response and other mass-independent attributes.

The same observation applies when \(\mu_s\) varies with the source position: its explicit multiplicative pathway cancels pointwise, while the source-position dependence of \(K_s\), \(K_s^\star\), and \(w_s\) remains.

\paragraph{Numerical stabilization.}
The implementation adds
\(\varepsilon_{\mathrm{num}}=10^{-8}\) to the normalization denominator.
The resulting response is
\begin{equation}
\begin{aligned}
    \widetilde h_s^{\,\varepsilon}(\mathbf p)
    &=
    \frac{\mu_s w_s(\mathbf p)K_s(\mathbf p)}
         {\mu_s K_s^\star+\varepsilon_{\mathrm{num}}}\\
    &=
    \frac{w_s(\mathbf p)K_s(\mathbf p)}
         {K_s^\star+\varepsilon_{\mathrm{num}}/\mu_s}.
\end{aligned}
\label{supp:eq:stabilized_mass_normalization}
\end{equation}
Source mass therefore remains through the effective denominator offset
\(\varepsilon_{\mathrm{num}}/\mu_s\).
Relative to the ideal response,
\begin{equation}
    \widetilde h_s^{\,\varepsilon}(\mathbf p)
    =
    \widetilde h_s^{\,0}(\mathbf p)
    \frac{\mu_s K_s^\star}
         {\mu_s K_s^\star+\varepsilon_{\mathrm{num}}}.
    \label{supp:eq:mass_stabilization_factor}
\end{equation}
Where \(\widetilde h_s^{\,0}(\mathbf p)\neq0\), the relative deviation is
\begin{equation}
    \left|
    \frac{
        \widetilde h_s^{\,\varepsilon}(\mathbf p)
        -\widetilde h_s^{\,0}(\mathbf p)
    }{
        \widetilde h_s^{\,0}(\mathbf p)
    }
    \right|
    =
    \frac{\varepsilon_{\mathrm{num}}}
         {\mu_s K_s^\star+\varepsilon_{\mathrm{num}}}.
    \label{supp:eq:mass_stabilization_error}
\end{equation}
For a fixed positive source response, this deviation tends to zero as
\(\varepsilon_{\mathrm{num}}\to0\).
When \(\mu_sK_s^\star\gg\varepsilon_{\mathrm{num}}\), cancellation is approximately preserved, but not exact.
The relevant quantity is the stabilizer relative to the source response, rather than its absolute magnitude.

\paragraph{Mass estimation and gradients.}
Although query-sample masses do not directly contribute to the impulse projection, the query samples can affect a density-based estimate of \(\mu_s\).
In the sampled non-KNN implementation, KDE uses the query samples together with the source.
Changing this sample set can therefore change the common source factor.
It still cancels in Eq.~\eqref{supp:eq:source_mass_cancellation}, but can affect the stabilized response in Eq.~\eqref{supp:eq:stabilized_mass_normalization}.

Holding \(K_s\), \(K_s^\star\), and \(w_s\) fixed, the sensitivity to the explicit source factor is
\begin{equation}
    \frac{\partial\widetilde h_s^{\,\varepsilon}(\mathbf p)}
         {\partial\mu_s}
    =
    \frac{
        \varepsilon_{\mathrm{num}}w_s(\mathbf p)K_s(\mathbf p)
    }{
        (\mu_sK_s^\star+\varepsilon_{\mathrm{num}})^2
    }.
    \label{supp:eq:source_mass_gradient}
\end{equation}
Without stabilization, this partial derivative is zero.
The current KDE estimator is evaluated without gradient propagation, so Eq.~\eqref{supp:eq:source_mass_gradient} describes numerical sensitivity rather than a gradient path through that estimator.
The denominator offset can nevertheless affect gradients through the spectral response and other kernel attributes.

\paragraph{Relation to the KNN evaluator.}
The KNN implementation already evaluates spectral products without an explicit source-mass factor:
\begin{equation}
    \widetilde h_s^{\,\mathrm{KNN}}(\mathbf p)
    =
    \frac{w_s(\mathbf p)K_s(\mathbf p)}
         {K_s^\star+\varepsilon_{\mathrm{num}}}.
    \label{supp:eq:knn_mass_free_normalization}
\end{equation}
For otherwise matched responses, using the same stabilizer in the mass-free and mass-weighted expressions is not algebraically equivalent for general \(\mu_s\).
Reproducing Eq.~\eqref{supp:eq:stabilized_mass_normalization} in mass-free form requires the offset
\(\varepsilon_{\mathrm{num}}/\mu_s\).
Floating-point rounding can introduce further differences even without stabilization.

Source-response normalization therefore explains why unit source mass leaves the ideal normalized kernel unchanged.
It does not remove the mesh mass matrix from spectral construction, and it is distinct from the later normalization of overlapping kernels during color blending.

\subsection{Output Clamping and Gradient Truncation}
\label{supp:clamping_analysis}

\paragraph{Signed-residual color formation.}
HKTex adds weighted signed color residuals to a global base color.
Let \(\mathbf r_s\) denote a residual and
\(\mathcal K_{\mathrm{HK}}(\mathbf p)\) the selected kernels at query point \(\mathbf p\).
Its raw and clipped RGB outputs are
\begin{equation}
\begin{aligned}
    \mathbf v_{\mathrm{HK}}(\mathbf p)
    &=
    \mathbf c_{\mathrm{base}}+
    \frac{
        \sum_{s\in\mathcal K_{\mathrm{HK}}(\mathbf p)}
        \alpha_s(\mathbf p)\mathbf r_s
    }{
        \max\!\left(
            1,
            \sum_{s\in\mathcal K_{\mathrm{HK}}(\mathbf p)}
            \alpha_s(\mathbf p)
        \right)
    },\\
    \mathbf C_{\mathrm{HK}}(\mathbf p)
    &=
    \operatorname{clip}_{[0,1]}
    \left(\mathbf v_{\mathrm{HK}}(\mathbf p)\right).
\end{aligned}
\label{supp:eq:hktex_raw_color}
\end{equation}
Even when the base color and individual residuals are constrained, their addition does not form a convex RGB blend and need not remain within \([0,1]^3\).

Residuals allow neighboring kernels to compensate for one another.
A positive correction can reduce dark leakage in an overlap while overshooting elsewhere in the correcting kernel's support.
Negative corrections can similarly produce undershoot.
Clamping maps these values to channel limits and can produce bright or dark saturated regions.

\paragraph{Gradient through output clipping.}
For a scalar raw channel value \(x\), define
\begin{equation}
    f(x)=\min(1,\max(0,x)).
    \label{supp:eq:scalar_clip}
\end{equation}
Away from the thresholds,
\begin{equation}
    f'(x)=
    \begin{cases}
        1,&0<x<1,\\
        0,&x<0\ \text{or}\ x>1.
    \end{cases}
    \label{supp:eq:clipping_derivative}
\end{equation}
At the thresholds, automatic differentiation follows the implementation's derivative convention.
The zero-gradient statement concerns raw values strictly outside the interval, not every output equal to zero or one.

For target RGB \(\mathbf y(\mathbf p)\), consider the channel-averaged point loss
\begin{equation}
    \mathcal L_{\mathbf p}
    =
    \frac{1}{3}
    \sum_{c\in\{R,G,B\}}
    \left(
        f(v_{\mathrm{HK},c}(\mathbf p))
        -y_c(\mathbf p)
    \right)^2.
    \label{supp:eq:clipped_point_loss}
\end{equation}
The gradient with respect to the raw channel is
\begin{equation}
    \frac{\partial\mathcal L_{\mathbf p}}
         {\partial v_{\mathrm{HK},c}}
    =
    \frac{2}{3}
    \left(C_{\mathrm{HK},c}-y_c\right)
    f'(v_{\mathrm{HK},c}),
    \label{supp:eq:raw_color_gradient}
\end{equation}
where the dependence on \(\mathbf p\) is omitted on the right-hand side.
Within a fixed kernel-selection branch, the contribution to any parameter \(\vartheta\) is
\begin{equation}
\begin{aligned}
    \frac{\partial\mathcal L_{\mathbf p}}{\partial\vartheta}
    &=
    \frac{2}{3}
    \sum_{c\in\{R,G,B\}}
    \left(C_{\mathrm{HK},c}-y_c\right)\\
    &\quad\cdot
    f'(v_{\mathrm{HK},c})
    \frac{\partial v_{\mathrm{HK},c}}{\partial\vartheta}.
\end{aligned}
\label{supp:eq:clipped_color_gradient}
\end{equation}
A raw channel outside \([0,1]\) contributes zero gradient even when the clipped prediction differs from its target.
For example, a raw value of 1.2 and a target of 0.7 yield a clipped value of 1 and a nonzero error, but no correction signal through the clipping operation.

Using a sum rather than a mean over RGB channels multiplies these squared-error gradients by three without changing the zero-gradient regions.
Other losses differentiated through the same clipped color are subject to the same clipping Jacobian.

\paragraph{Local truncation and shared parameters.}
Clipping blocks the direct correction signal from the affected query and channel.
It does not permanently freeze the contributing kernel: other points, channels, or losses can update shared parameters and bring the raw output back into range.
Nevertheless, the out-of-range region supplies no direct color gradient through this branch.

Residual compensation and clipping are distinct effects.
The former permits interactions between overlapping kernels; the latter can remove the gradient needed to correct their out-of-range predictions.
This mechanism can contribute to reconstruction artifacts, but does not explain every error made by HKTex.

\paragraph{Bounded RGB blending in CutTex.}
CutTex learns colors \(\mathbf c_s\in[0,1]^3\) and combines them using non-negative normalized weights:
\begin{equation}
    \mathbf C(\mathbf p)
    =
    \sum_s\pi_s(\mathbf p)\mathbf c_s,
    \qquad
    \pi_s(\mathbf p)\geq0,\quad
    \sum_s\pi_s(\mathbf p)=1.
    \label{supp:eq:convex_rgb_blend}
\end{equation}
The resulting convex combination remains within \([0,1]^3\).
The nearest-kernel fallback is bounded as well.
Output clipping is therefore unnecessary for enforcing RGB bounds in the ordinary normalized mixture, even if a defensive clamp is retained for numerical safety.

For the same channel-averaged squared-error objective applied to CutTex's output, holding the mixture weights fixed gives
\begin{equation}
    \frac{\partial\mathcal L_{\mathbf p}}
         {\partial c_{s,c}}
    =
    \frac{2}{3}\pi_s(\mathbf p)
    \left(C_c(\mathbf p)-y_c(\mathbf p)\right).
    \label{supp:eq:bounded_color_gradient}
\end{equation}
There is no additional out-of-range clipping factor in this expression.
Projecting per-kernel colors into their allowed range after an optimizer update is distinct from clipping the predicted color inside the loss computation.
Bounded blending avoids saturation caused by signed-residual overshoot, while small mixture weights and saturated cut or height sigmoids can still limit optimization.

\paragraph{Clamping diagnostics.}
A white or black rendered region alone is not evidence of clipping.
Diagnosis requires the raw RGB values before clipping, channelwise out-of-range masks, and gradients with respect to those raw values.
These quantities separate valid extreme colors from predictions whose local correction signal is truncated.

\begin{figure}[h]
    \centering
    \includegraphics[width=0.97\linewidth]{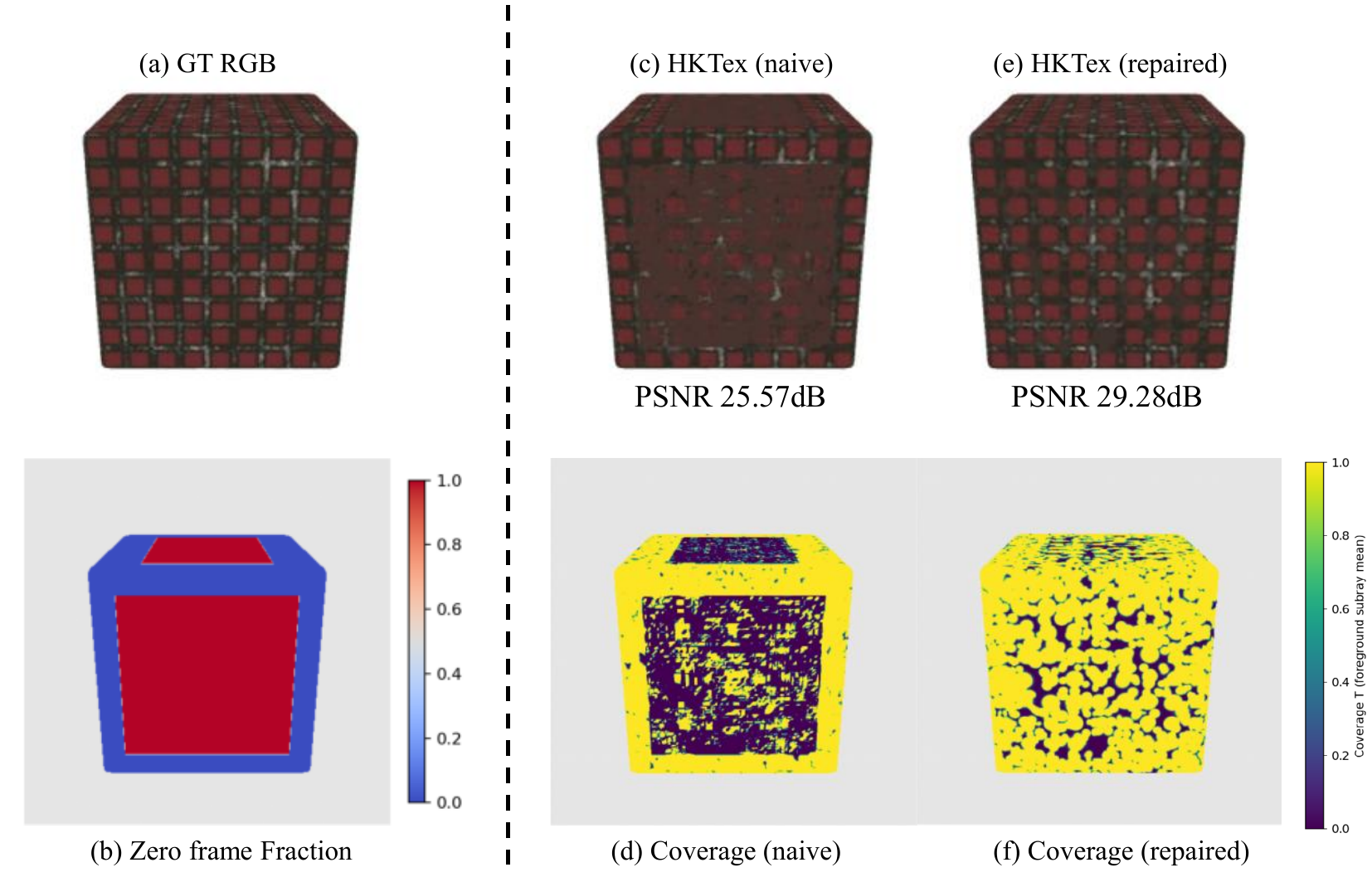}
    \caption{Effect of degenerate tangent frames on texture reconstruction. Regions with zero tangent frames (b) closely coincide with regions of insufficient kernel coverage (d), resulting in severe texture degradation (c). Correcting the degenerate frames substantially improves kernel coverage (f) and reconstruction quality (e).}
    \label{fig:degenerate_frames}
\end{figure}

\subsection{Degenerate Tangent Frames}
During spectral precomputation, HKTex constructs anisotropic Laplacians using local tangent frames derived from principal curvature directions. Specifically, the principal directions at the three vertices of each triangle are averaged and projected onto its tangent plane to establish a reference direction. On planar regions, where principal curvature directions are not uniquely defined, this procedure may yield zero tangent vectors. The resulting degenerate frames can produce zero rows in the assembled Laplacian, disrupting heat diffusion even on geometrically connected surfaces. As shown in Fig.~\ref{fig:degenerate_frames}(b--d), regions with degenerate frames closely coincide with regions of insufficient kernel coverage, resulting in severe texture degradation despite sufficient kernel density.

A simple remedy is to use a normalized triangle edge as the reference direction whenever the projected direction is degenerate, while retaining all valid frames. The anisotropic Laplacians and their spectral bases are then recomputed using the corrected frames before texture fitting. This correction restores diffusion connectivity without modifying the mesh geometry or introducing additional learnable parameters. As shown in Fig.~\ref{fig:degenerate_frames}(e,f), it substantially improves kernel coverage and reconstruction quality, increasing the PSNR from 25.57 to 29.28~dB in the displayed view. Although this simple fallback resolves frame degeneracy, it does not guarantee spatial consistency of the resulting direction field.

\section{Additional Experiments}
\label{supp:additional_experiments}

\subsection{Dataset Construction}
\label{supp:dataset_construction}

We evaluate CutTex on TexVerse~\cite{zhang2025texverse}, whose metadata contains approximately 859,000 assets, including approximately 160,000 with 8K texture-file entries. We select static meshes with fewer than 120,000 vertices and screen them for GLB loading, texture decoding, closedness, connectivity, texture coverage, and spectral basis computation. Six-direction BaseColor renderings are inspected to assess visible texture coverage and object completeness.

We select 320 and 42 assets for texture-fitting and multi-view comparisons, and 110 and 30 assets for their respective component ablations. Each multi-view group is a subset of its corresponding texture-fitting group. The comparison and ablation groups are disjoint, yielding 430 distinct asset UIDs. Quantitative results are reported on assets with complete results for all methods or configurations included in the corresponding comparison.

\subsection{Quantitative Comparisons on TexVerse}
\label{supp:texverse_comparison}

\paragraph{Comparison setup.}
For texture fitting, we compare CutTex with HKTex~\cite{foti2026hktex}, Instant-NGP, INFs, and Image-GS. For multi-view fitting, we report comparisons with HKTex. Both tasks also include an increased-budget HKTex variant targeting CutTex's forward-storage size on the same asset.

\paragraph{Evaluation protocol.}
We evaluate the FP32 models using five matched \(2048\times2048\) views at four samples per pixel. Foreground pixels are identified by the first intersection of each pixel-center primary ray with the ground-truth mesh. RGB values are divided by 255 before evaluation. MSE averages squared RGB errors over foreground pixels and color channels, and per-view PSNR is computed as \(-10\log_{10}(\mathrm{MSE})\). SSIM and MS-SSIM use foreground-normalized local windows. For spatial SqueezeNet LPIPS, we replace predicted background pixels with ground-truth pixels and average the resulting distances over the ground-truth foreground. Metrics are averaged over views and then across assets; the tables report mean values. Storage is measured in KB for the FP32 forward representation.

\begin{figure*}[t]
    \centering
    \includegraphics[width=0.97\linewidth]{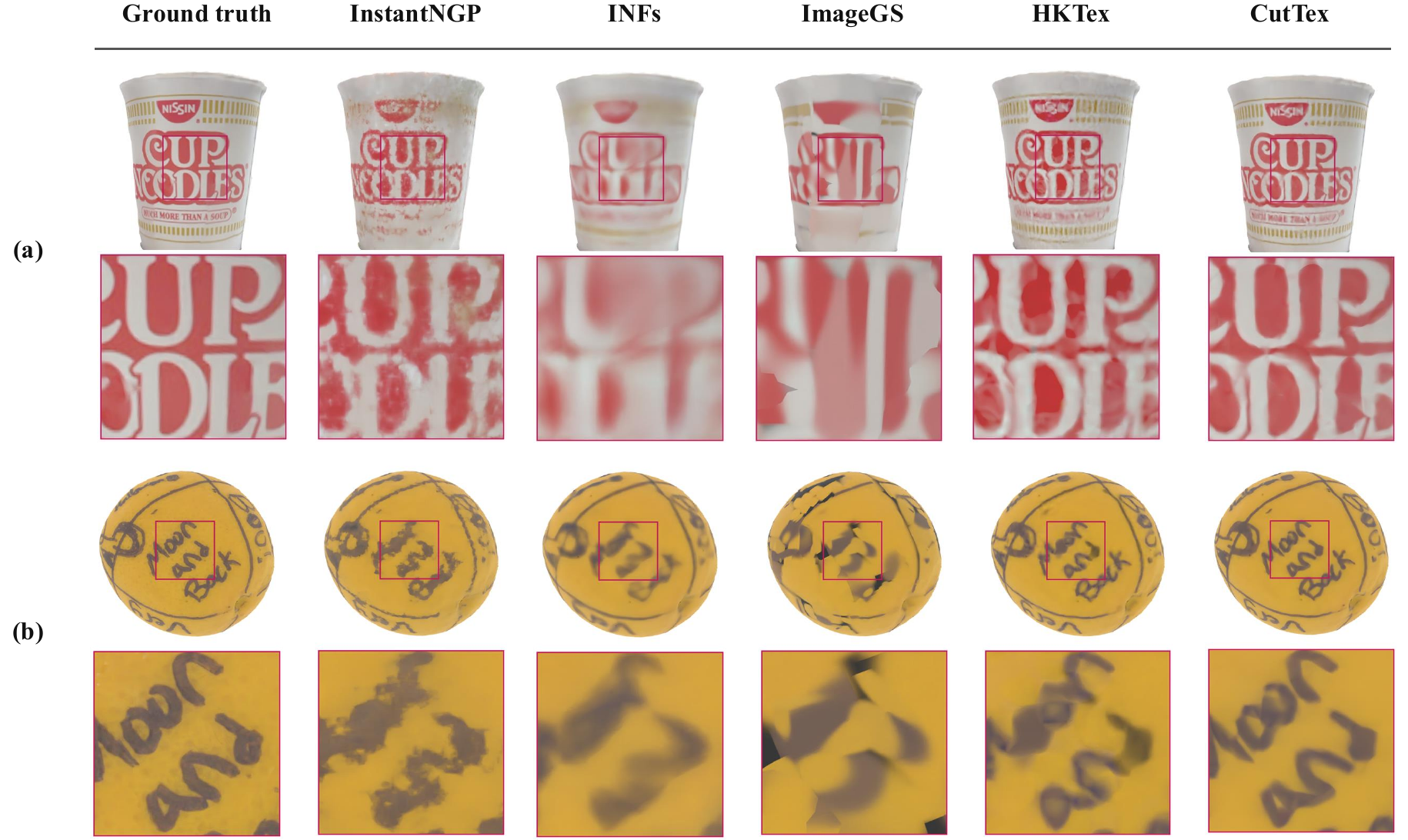}
    \caption{Texture-fitting comparisons on TexVerse.}
    \label{fig:baseline}
\end{figure*}

\begin{table*}[t]
    \centering
    \caption{Texture-fitting comparisons on TexVerse. All entries report mean values over the evaluated assets. Increased-budget HKTex targets the storage size of CutTex. Bold and underline indicate the best and second-best reported values, respectively.}
    \label{supp:tab:texverse_uv_comparison}
    \small
    \setlength{\tabcolsep}{4pt}
    \begin{tabular}{@{}lcccccc@{}}
        \toprule
        Method & PSNR & LPIPS & SSIM & MS-SSIM & MSE & Storage \\
        & (dB $\uparrow$) & ($\times10^{-2}$, $\downarrow$) & (\% $\uparrow$) & (\% $\uparrow$) & ($\times10^{-3}$, $\downarrow$) & (KB $\downarrow$) \\
        \midrule
        Instant-NGP & 26.62 & 29.42 & 84.28 & 77.82 & 4.788 & \textbf{104.95} \\
        INFs & 27.15 & 31.88 & 84.64 & 79.08 & 4.496 & \underline{145.91} \\
        Image-GS & 24.16 & 33.09 & 81.68 & 75.42 & 93.14 & 367.94 \\
        \midrule
        HKTex & 29.10 & 28.32 & 85.35 & 81.76 & 3.870 & 189.76 \\
        Incr.\ HKTex & \underline{29.31} & \underline{28.01} & \underline{85.50} & \underline{82.29} & \underline{3.760} & 250.63 \\
        CutTex (ours) & \textbf{30.92} & \textbf{23.85} & \textbf{87.56} & \textbf{86.48} & \textbf{2.670} & 251.41 \\
        \bottomrule
    \end{tabular}
    \vspace{-0.4em}
\end{table*}

\begin{table*}[t]
    \centering
    \caption{Multi-view fitting comparisons on TexVerse. All entries report mean values. Bold and underline indicate the best and second-best reported values, respectively.}
    \label{supp:tab:texverse_multiview_comparison}
    \small
    \setlength{\tabcolsep}{4pt}
    \begin{tabular}{@{}lcccccc@{}}
        \toprule
        Method & PSNR & LPIPS & SSIM & MS-SSIM & MSE & Storage \\
        & (dB $\uparrow$) & ($\times10^{-2}$, $\downarrow$) & (\% $\uparrow$) & (\% $\uparrow$) & ($\times10^{-3}$, $\downarrow$) & (KB $\downarrow$) \\
        \midrule
        HKTex & 24.61 & 29.06 & 80.37 & 76.48 & 5.720 & \textbf{165.82} \\
        Incr.\ HKTex & \underline{24.67} & \underline{28.72} & \underline{80.53} & \underline{76.80} & \underline{5.690} & \underline{180.50} \\
        CutTex (ours) & \textbf{25.82} & \textbf{24.98} & \textbf{82.35} & \textbf{80.03} & \textbf{4.900} & 197.85 \\
        \bottomrule
    \end{tabular}
\end{table*}

\paragraph{Results.}
Table~\ref{supp:tab:texverse_uv_comparison} shows that CutTex improves all five mean reconstruction metrics over HKTex and its increased-budget variant. Compared with HKTex, CutTex increases mean PSNR by 1.82~dB and reduces mean MSE by 31.0\%. At nearly identical mean storage, it achieves a 1.61~dB PSNR gain over increased-budget HKTex.
Figure~\ref{fig:baseline} shows qualitative texture-fitting comparisons with the four standard baselines on two TexVerse assets.

For multi-view fitting, Table~\ref{supp:tab:texverse_multiview_comparison} shows that CutTex improves all five mean reconstruction metrics over both HKTex variants, increasing PSNR by 1.21~dB and reducing MSE by 14.3\% relative to HKTex.

\subsection{Component Ablations}
\label{supp:component_ablation}

\paragraph{Experimental setup.}
Starting from HKTex, we progressively introduce bounded RGB blending, cut lines with boundary-guided refinement, virtual-height weighting, and relative-height gating. For these ablations, all configurations share the same HKTex initialization and HKTex warm-up over the first 400 optimization steps, and replay identical surface-sample or training-ray batches after branching. Cut-enabled configurations include the normal-based response filtering described in Sec.~\ref{supp:backface}. No cut revocation is applied. The texture-fitting results aggregate five batches of assets with different initialization details, while the initialization remains shared across configurations within each asset.

\paragraph{Evaluation protocol.}
Unlike the comparisons in Sec.~\ref{supp:texverse_comparison}, the ablations use five unlit \(512\times512\) BaseColor views for texture fitting and 20 held-out \(256\times256\) views for multi-view fitting, with the latter rendered at 32 samples per pixel without denoising in display sRGB. MSE and PSNR are computed over foreground pixels, SSIM uses \(7\times7\) windows within the foreground mask, and LPIPS is evaluated on the full matched images. We additionally report MS-SSIM. Metrics are averaged over views and then across assets. Storage measures the FP32 forward payload in decimal KB, excluding shared mesh and spectral data.

\begin{table*}[t]
    \centering
    \caption{Progressive component ablations for texture fitting on 110 TexVerse assets. Each configuration adds the indicated component to the preceding configuration. Bold indicates the best reported value in each column.}
    \label{supp:tab:texverse_uv_ablation}
    \small
    \setlength{\tabcolsep}{6pt}
    \begin{tabular}{@{}lcccccc@{}}
        \toprule
        Configuration & MSE $\downarrow$ & PSNR $\uparrow$ & SSIM $\uparrow$ & MS-SSIM $\uparrow$ & LPIPS $\downarrow$ & Storage (KB $\downarrow$) \\
        \midrule
        HKTex & 0.0036465 & 26.586 & 0.7344 & 0.9736 & 0.11947 & \textbf{199.87} \\
        + Bounded RGB blending & 0.0038036 & 26.363 & 0.7282 & 0.9726 & 0.12340 & 199.91 \\
        + Cut lines & 0.0027386 & 27.927 & 0.7809 & 0.9798 & 0.09787 & 244.37 \\
        + Virtual heights & 0.0026526 & 28.140 & 0.7872 & 0.9807 & 0.09560 & 264.40 \\
        + Relative-height gating (CutTex) & \textbf{0.0026044} & \textbf{28.226} & \textbf{0.7897} & \textbf{0.9811} & \textbf{0.09186} & 264.43 \\
        \bottomrule
    \end{tabular}
\end{table*}

\begin{table*}[t]
    \centering
    \caption{Progressive component ablations for multi-view fitting on TexVerse assets with complete results for all configurations. Each configuration adds the indicated component to the preceding configuration. Bold indicates the best reported value in each column.}
    \label{supp:tab:texverse_multiview_ablation}
    \small
    \setlength{\tabcolsep}{6pt}
    \begin{tabular}{@{}lcccccc@{}}
        \toprule
        Configuration & MSE $\downarrow$ & PSNR $\uparrow$ & SSIM $\uparrow$ & MS-SSIM $\uparrow$ & LPIPS $\downarrow$ & Storage (KB $\downarrow$) \\
        \midrule
        HKTex & 0.0009375 & 30.804 & 0.8791 & 0.9782 & 0.03516 & 165.38 \\
        + Bounded RGB blending & 0.0009550 & 30.762 & 0.8773 & 0.9788 & 0.03822 & \textbf{165.36} \\
        + Cut lines & 0.0008832 & 31.030 & 0.8816 & 0.9800 & 0.03404 & 166.95 \\
        + Virtual heights & 0.0007404 & 31.797 & 0.8945 & 0.9827 & 0.02524 & 183.60 \\
        + Relative-height gating (CutTex) & \textbf{0.0007200} & \textbf{31.923} & \textbf{0.8971} & \textbf{0.9831} & \textbf{0.02343} & 183.60 \\
        \bottomrule
    \end{tabular}
\end{table*}

\begin{figure*}[t]
    \centering
    \includegraphics[width=\textwidth]{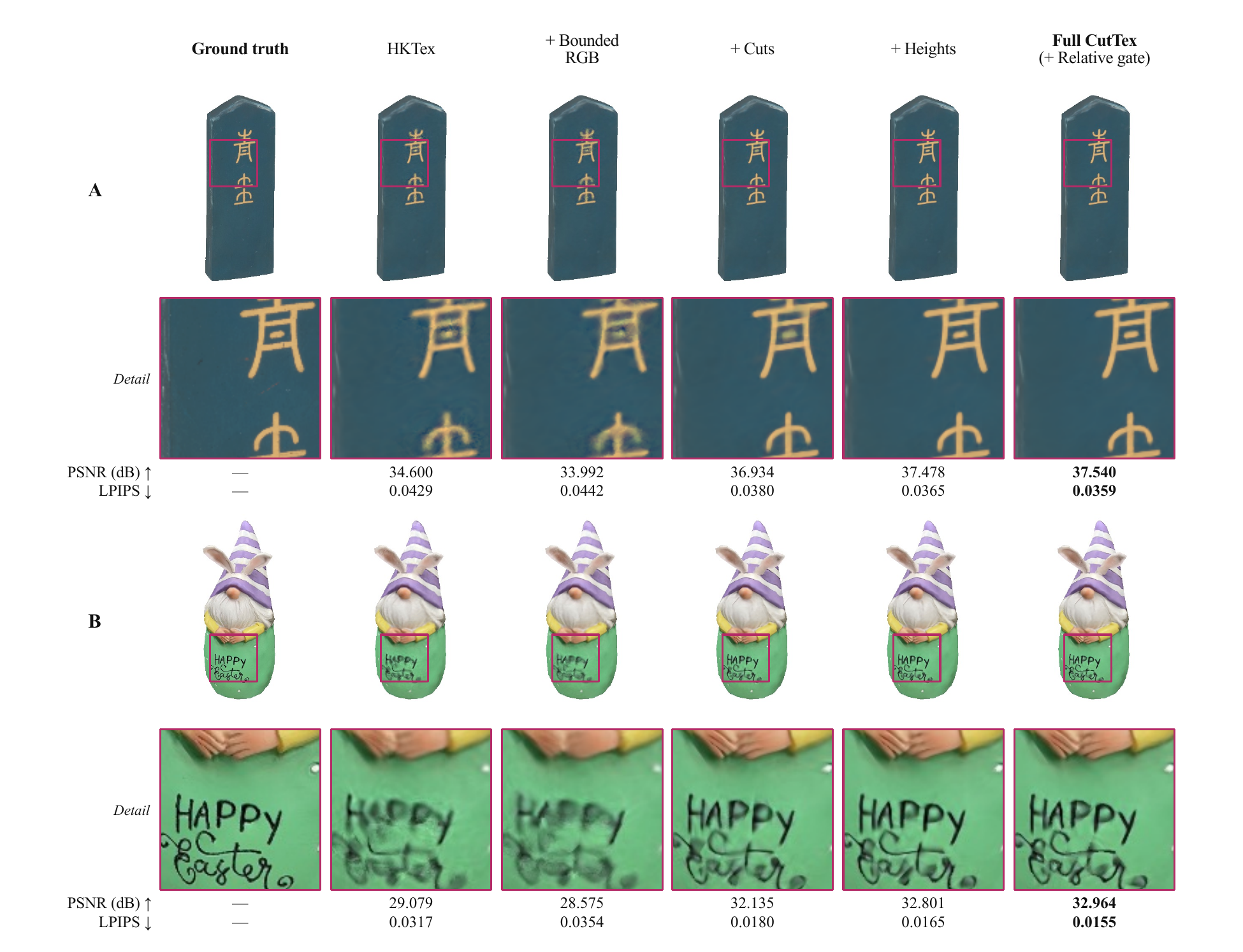}
    \caption{Progressive texture-fitting ablations on Ink Cake and Gnome Bunny.}
    \label{supp:fig:uv_ablation_examples}
\end{figure*}

\paragraph{Results.}
As shown in Tables~\ref{supp:tab:texverse_uv_ablation} and~\ref{supp:tab:texverse_multiview_ablation}, bounded RGB blending alone slightly degrades most mean reconstruction metrics in both tasks, although multi-view MS-SSIM improves slightly. Introducing cut lines and boundary-guided refinement provides the largest incremental improvement in texture fitting, while virtual heights yield the largest MSE reduction in multi-view fitting. Relative-height gating further improves reconstruction quality in both tasks. Figure~\ref{supp:fig:uv_ablation_examples} illustrates these effects on two assets, where cuts sharpen character boundaries and height-based blending further improves local color separation.

\subsection{Additional Reconstruction Analysis}
\label{supp:additional_visualizations}

\begin{figure*}[t]
    \centering
    \includegraphics[width=0.82\textwidth]{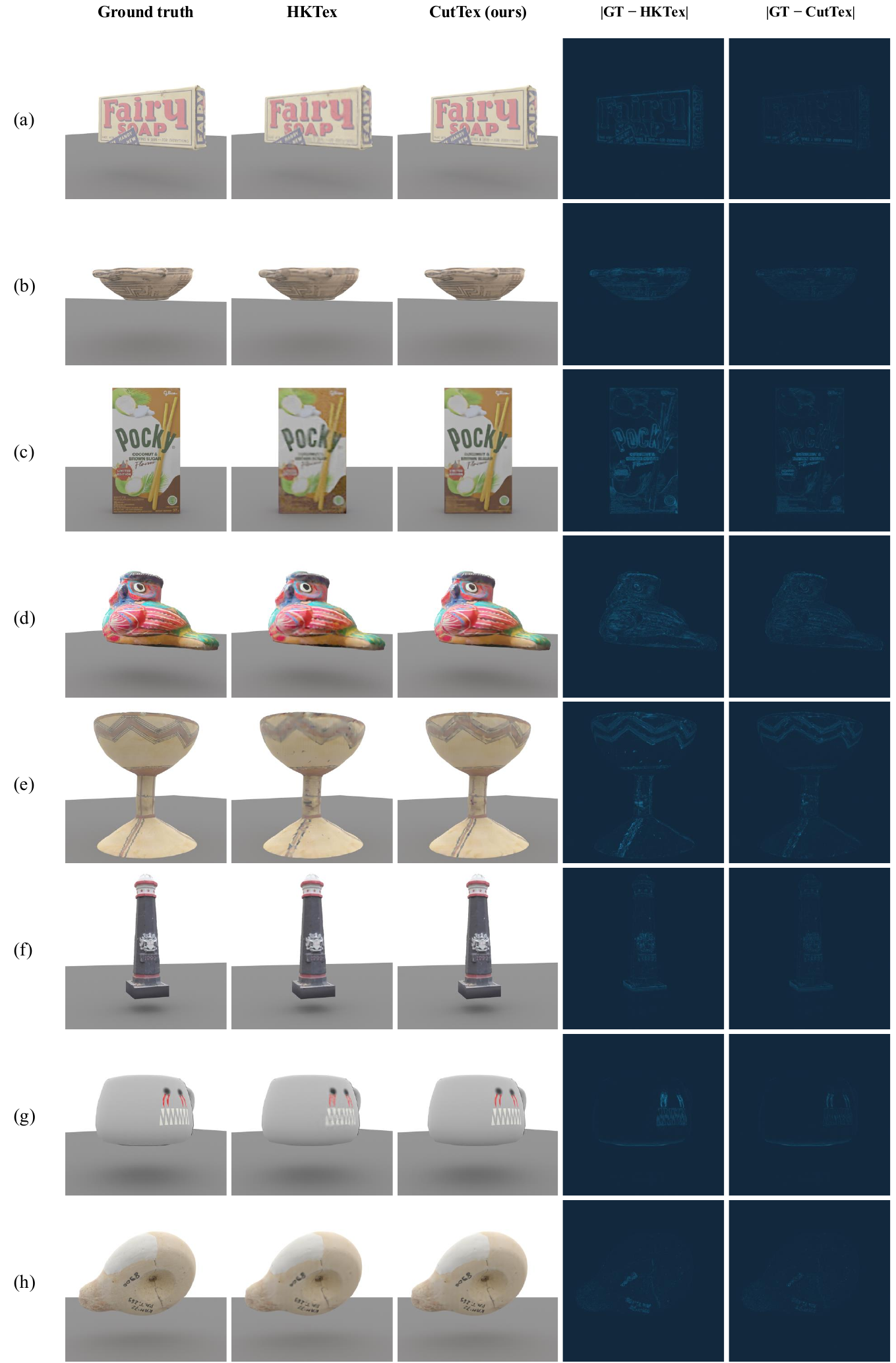}
    \caption{Texture-map fitting results for HKTex and CutTex. The last two columns show absolute differences from ground truth.}
    \label{supp:fig:qualitative_uv}
\end{figure*}

\begin{figure*}[t]
    \centering
    \includegraphics[width=0.82\textwidth]{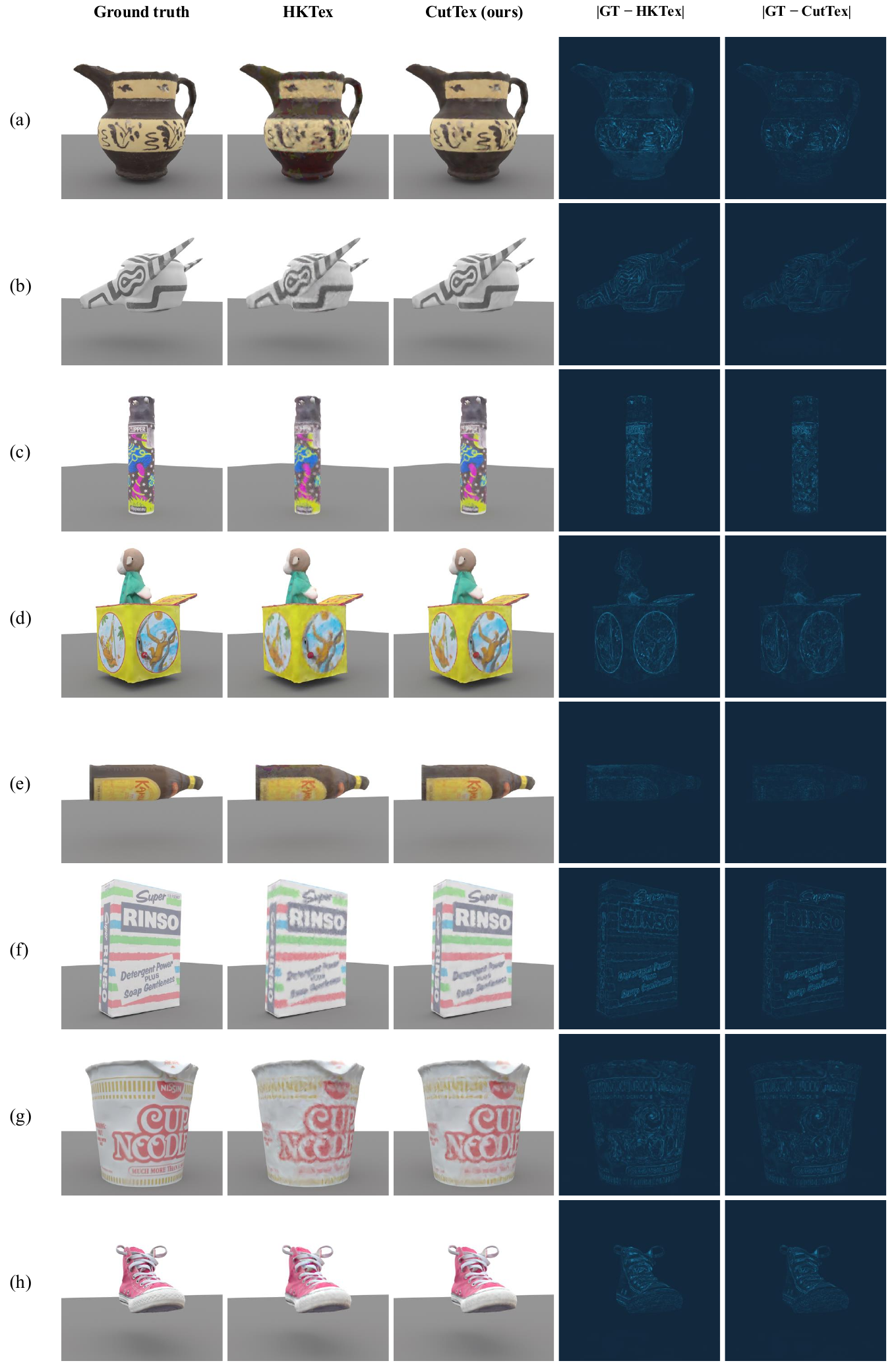}
    \caption{Multi-view image fitting results for HKTex and CutTex. The last two columns show absolute differences from ground truth.}
    \label{supp:fig:qualitative_mv}
\end{figure*}

\paragraph{Qualitative comparisons.}
Figures~\ref{supp:fig:qualitative_uv} and~\ref{supp:fig:qualitative_mv} show texture-map fitting and multi-view image fitting results, respectively.
Each example includes ground truth, HKTex, CutTex, and absolute difference maps.
CutTex exhibits visibly smaller reconstruction errors than HKTex in the displayed examples.
The improvement is particularly apparent around lettering and other sharp color boundaries.

\begin{figure*}[t]
    \centering
    \includegraphics[width=\textwidth]{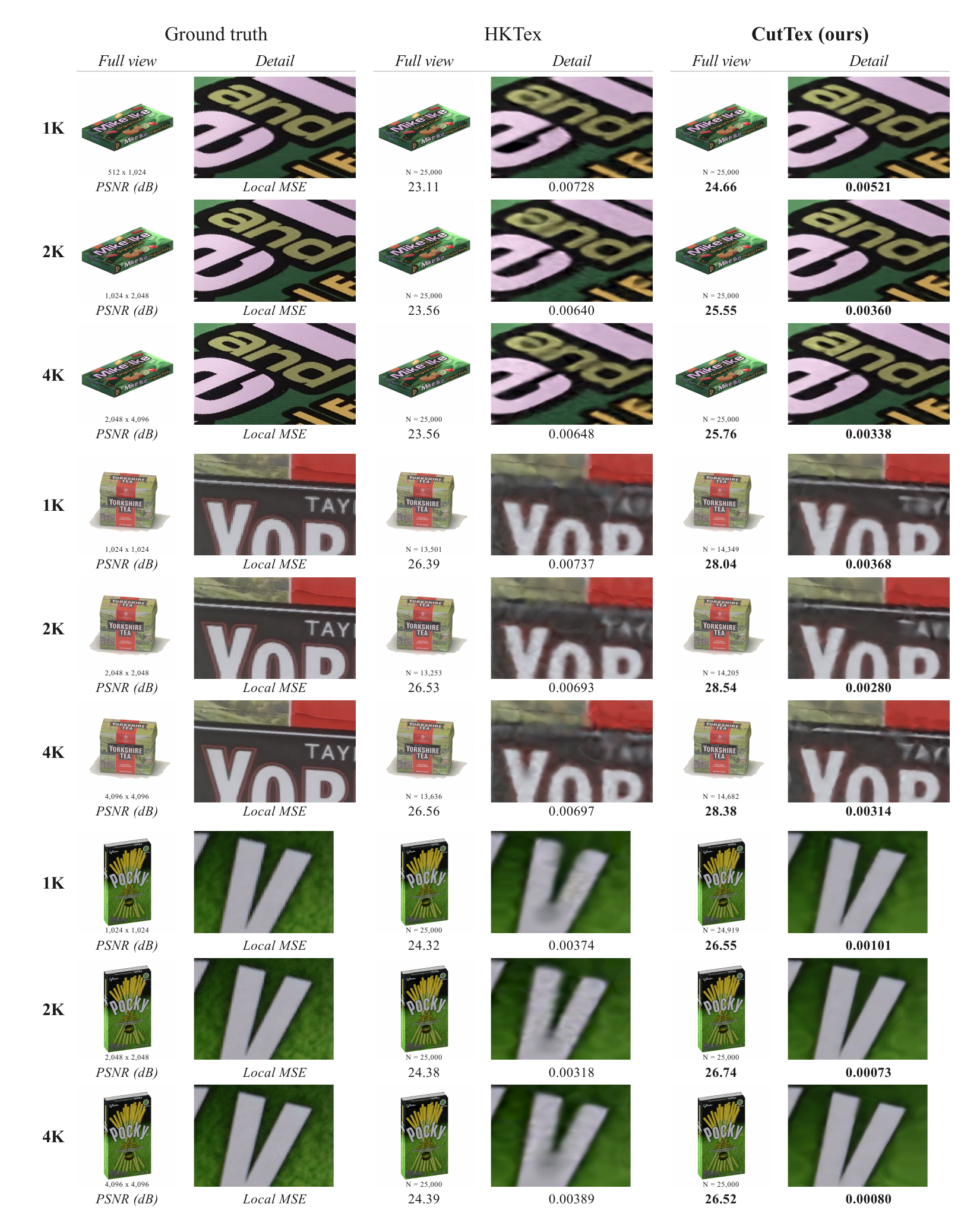}
    \caption{Effect of input texture resolution on three TexVerse assets. Both methods are independently fitted at three input resolutions.}
    \label{supp:fig:input_texture_resolution}
\end{figure*}

\paragraph{Input texture resolution.}
We fit HKTex and CutTex to 1K, 2K, and 4K versions of the same BaseColor textures, using \(P=5\), 5,000 optimization steps, and a kernel-count limit of 25,000. Both methods share the same 1,000-kernel initialization and 400-step prefix within each resolution setting. Meshes and evaluation views are fixed across resolutions, with Candy Box using a shared planar subdivision for spectral precomputation. As shown in Fig.~\ref{supp:fig:input_texture_resolution}, CutTex achieves higher PSNR and lower local MSE in all 9 evaluated asset--resolution pairs. Higher input resolution does not necessarily improve reconstruction under the same kernel-count limit, as observed on Yorkshire Tea and Pocky.

\begin{figure*}[t]
    \centering
    \includegraphics[width=\textwidth]{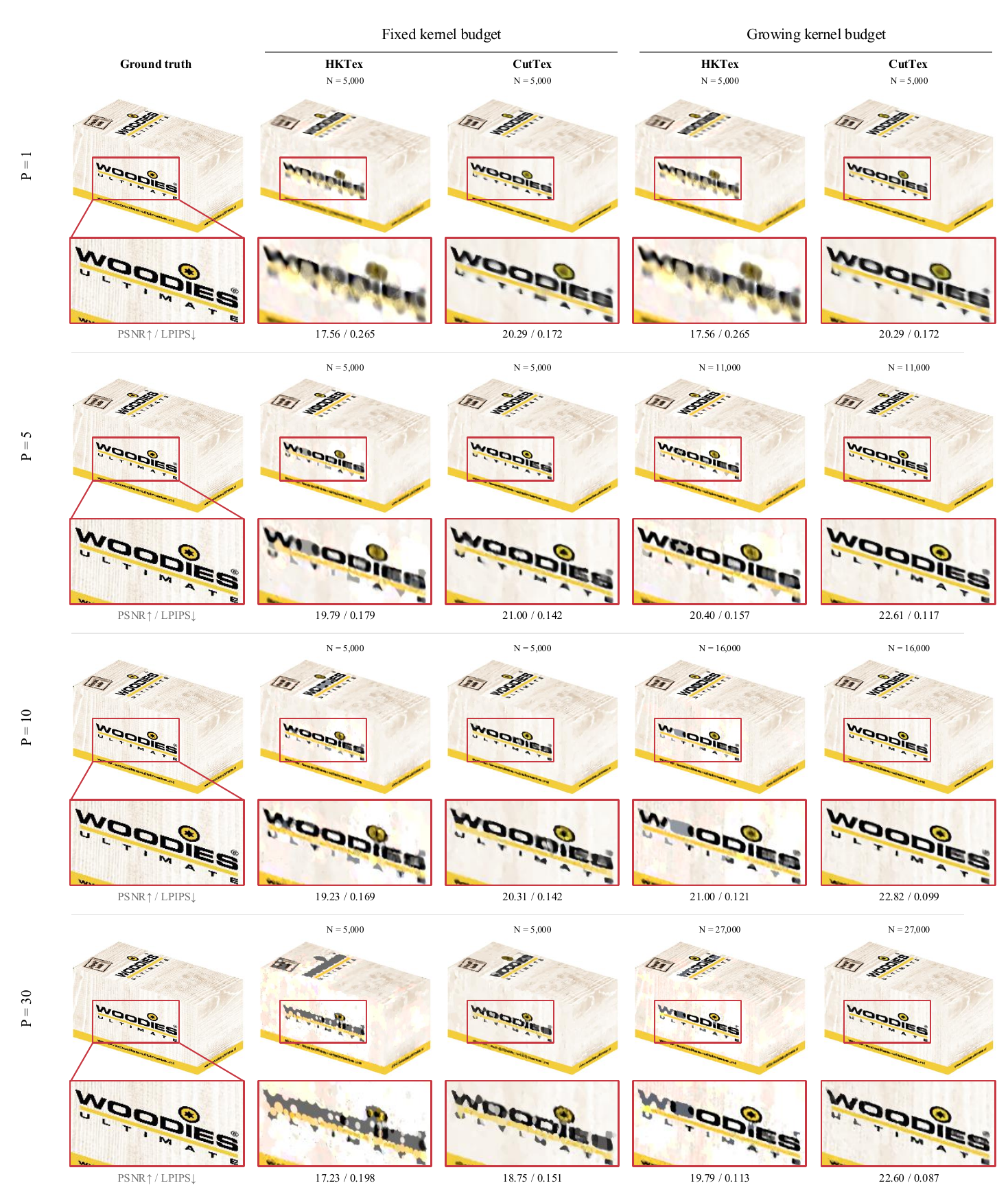}
    \caption{Effect of response power and kernel capacity on Woodies. We compare HKTex and CutTex at \(P=1,5,10,30\) under fixed and increasing kernel-count limits. Each configuration shows the same viewpoint and lettering crop. PSNR and LPIPS are averaged over five evaluation views.}
    \label{supp:fig:kernel_power_capacity}
\end{figure*}

\paragraph{Response power and kernel capacity.}
Increasing the response power \(P\) before spatial response filtering concentrates kernel influence but may reduce effective coverage. We compare HKTex and CutTex on Woodies using \(P\in\{1,5,10,30\}\) under two settings: a fixed kernel-count limit of 5,000, and increasing limits of 5,000, 11,000, 16,000, and 27,000, respectively. Each configuration uses a fixed response power throughout 5,000 optimization steps, with shared initialization and a common sampling sequence replayed from the \(P=1\) setting. Figure~\ref{supp:fig:kernel_power_capacity} shows that increasing \(P\) beyond five reduces PSNR under the fixed budget, while increasing the kernel budget at the same high \(P\) improves lettering reconstruction. CutTex achieves higher PSNR than HKTex in every matched setting. Under the increasing budgets, CutTex achieves 22.82~dB PSNR and 0.099 LPIPS at \(P=10\), compared with 22.60~dB and 0.087 at \(P=30\), indicating a trade-off between pixel-level accuracy and perceptual similarity. These results illustrate the interplay between response concentration and kernel capacity on this asset.

\section{Encoding Additional Material Attributes}
\label{supp:material_attributes}

Although albedo, metalness, and roughness describe different physical properties, their spatial variations often share common material regions and boundaries.
This alignment motivates representing the PBR maps with a shared kernel set, rather than fitting a separate set for each map.

We retain the RGB color \(\mathbf c_s\) as albedo and augment each kernel with metalness \(b_s\) and roughness \(r_s\).
The extended representation is
\begin{equation}
\begin{aligned}
    \mathcal G_s^{\mathrm{mat}}
    &=
    \bigl(
        \mathbf p_s^\star,\theta_s,\eta_s,\tau_s,\varsigma_s,
        \boldsymbol{\ell}_s,h_s,\mathbf a_s
    \bigr),\\[3pt]
    \mathbf a_s
    &=
    \bigl(
        \mathbf c_s^\top,b_s,r_s
    \bigr)^\top
    \in[0,1]^5.
\end{aligned}
\label{supp:eq:material_kernel}
\end{equation}
Metalness and roughness require only two additional scalar values per kernel.
Each kernel stores separate attribute values while sharing its position, shape, cut, and virtual height across the maps.

At a surface point \(\mathbf p\), all attributes are reconstructed using the same normalized weights:
\begin{equation}
    \widehat{\mathbf a}(\mathbf p)=
    \sum_{s\in\mathcal K(\mathbf p)}
    \pi_s(\mathbf p)\mathbf a_s.
    \label{supp:eq:attribute_field}
\end{equation}
Cuts control material boundaries, while virtual heights regulate contributions in overlapping regions.
The same nearest-kernel fallback applies to all channels.
The resulting albedo, metalness, and roughness fields are supplied to the renderer.

\begin{figure*}[t]
    \centering
    \includegraphics[width=\textwidth]{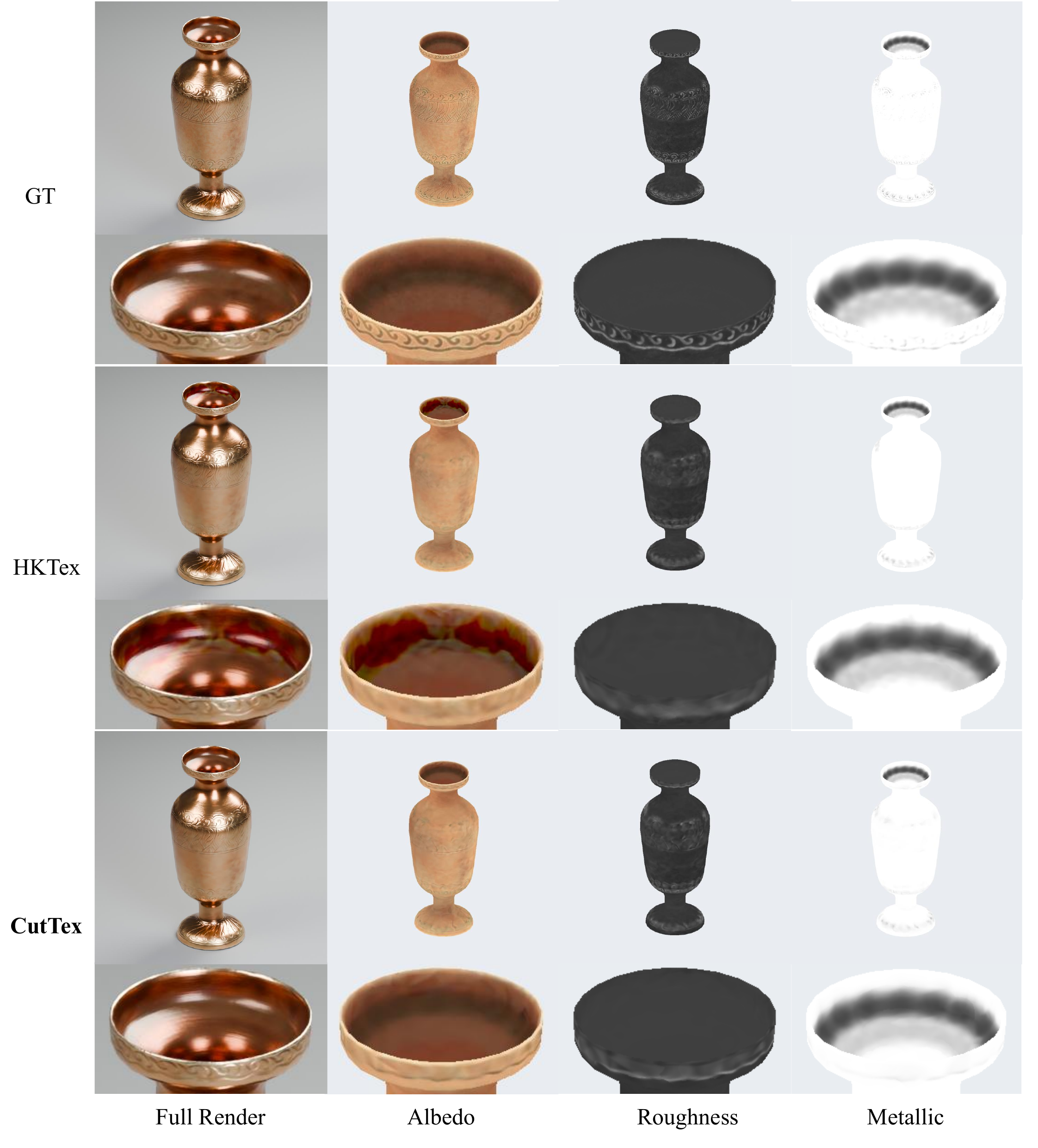}
    \caption{Encoding material attributes with shared kernels.
    Target attributes, HKTex, and CutTex are compared through albedo, metalness, and roughness maps and renderings under identical geometry, lighting, and BRDF settings.}
    \label{supp:fig:material_attributes}
\end{figure*}

Given target PBR maps and surface samples \(\mathcal P\), the shared representation can be fitted jointly using
\begin{equation}
\begin{aligned}
    \mathcal L_{\mathrm{PBR}}
    =
    \frac{1}{|\mathcal P|}
    \sum_{\mathbf p\in\mathcal P}
    \Bigl[
        &\lambda_{\mathrm{alb}}
        \|\mathbf C(\mathbf p)-\mathbf c_{\mathrm{gt}}(\mathbf p)\|_2^2\\
        &+\lambda_{\mathrm{met}}
        \bigl(\widehat b(\mathbf p)-b_{\mathrm{gt}}(\mathbf p)\bigr)^2\\
        &+\lambda_{\mathrm{rough}}
        \bigl(\widehat r(\mathbf p)-r_{\mathrm{gt}}(\mathbf p)\bigr)^2
    \Bigr].
\end{aligned}
\label{supp:eq:attribute_loss}
\end{equation}
The coefficients balance the reconstruction losses of the three attributes.
Joint supervision allows the shared kernel layout to account for spatial detail across all three maps.
Figure~\ref{supp:fig:material_attributes} compares the attribute fields and their rendered appearance.

\section{Limitations}
\label{supp:limitations}

\paragraph{Fine details and complex boundaries.}
CutTex improves boundary expression but can still exhibit blur and artifacts on very narrow features, corners, or intersecting boundaries.
A single cut gives each kernel one locally linear boundary, so complex structure may require additional smaller kernels.
Reconstruction also depends on the kernel budget, heat-response bandwidth, sampling, and joint optimization.
The differentiable cut has a finite transition width rather than an exact mathematical discontinuity.

\paragraph{Cost and inherited constraints.}
Each kernel adds a height value, and each enabled cut adds three stored values.
Compact encoding and optional revocation reduce unnecessary overhead but do not eliminate the additional representation cost.
CutTex also inherits HKTex's spectral preprocessing, mesh-related storage, and geometric compatibility requirements.
Our improvements target surface attributes, not these computational bottlenecks or geometry reconstruction.

\section{Code and Reproduction}
\label{supp:code}

The supplementary code includes CutTex's implementation, texture and multi-view fitting configurations, a bundled example mesh, HKTex comparison scripts, and compact texture encoding and decoding.
The README provides additional usage instructions.
The following commands are run from the repository root with Mamba installed.

\paragraph{Environment setup.}
Create the environment, install CutTex, and fetch the pinned HKTex dependency:
\begin{quote}
\footnotesize
\begin{verbatim}
mamba env create -f environment.yml && \
mamba run -n cuttex pip install -e . && \
mamba run -n cuttex \
  python scripts/setup_hktex.py
\end{verbatim}
\end{quote}

\paragraph{Example fitting.}
Fit CutTex to the bundled UV-textured example:
\begin{quote}
\footnotesize
\begin{verbatim}
mamba run -n cuttex python train.py \
  --gpu 0 \
  --config configs/texture_cuttex.yaml \
  --output-dir outputs/cuttex_uv
\end{verbatim}
\end{quote}
A custom textured mesh can be specified with
\texttt{--mesh-path}.

\section*{LLM Usage Statement}
The authors used OpenAI's GPT-6 solely in an assistive capacity to edit or refine author-produced content related to manuscript writing, related work and citations, code and implementation, and experimental work. For a small number of illustrative figures, GPT-6 was also used to assist in writing plotting code exclusively to improve visual presentation and readability. The authors manually revised the AI-assisted plotting code, rendered the figures, and further refined and carefully reviewed the resulting visualizations to ensure their accuracy and faithful representation of the intended content. No generative image models were used. No LLMs or generative AI tools were used to generate synthetic data, create or annotate datasets, or develop research ideas, hypotheses, claims, or conclusions. Neither the full manuscript nor substantial portions of it were submitted to an LLM provider for reviewer-style feedback. The authors take full responsibility for all submitted content.

{\small
    \bibliographystyle{ieeenat_fullname}
    \bibliography{references}

@article{kerbl20233dgs,
  author  = {Kerbl, Bernhard and Kopanas, Georgios and Leimk{\"u}hler, Thomas and Drettakis, George},
  title   = {{3D} {G}aussian Splatting for Real-Time Radiance Field Rendering},
  journal = {ACM Transactions on Graphics},
  volume  = {42},
  number  = {4},
  pages   = {1--14},
  year    = {2023},
  doi     = {10.1145/3592433}
}

@inproceedings{foti2026hktex,
  author    = {Foti, Simone and Korkmaz, Caner and Zafeiriou, Stefanos and Birdal, Tolga},
  title     = {Heat {K}ernel {T}extures: the {G}eodesic {G}aussians That Do Not Splat},
  booktitle = {Computer Vision -- ECCV 2026},
  publisher = {Springer Nature Switzerland},
  pages     = {306--323},
  year      = {2026},
  doi       = {10.1007/978-3-032-37595-7_17}
}

@article{burley2008ptex,
  author  = {Burley, Brent and Lacewell, Dylan},
  title   = {{P}tex: {P}er-{F}ace Texture Mapping for Production Rendering},
  journal = {Computer Graphics Forum},
  volume  = {27},
  number  = {4},
  pages   = {1155--1164},
  year    = {2008},
  doi     = {10.1111/j.1467-8659.2008.01253.x}
}

@article{yuksel2010meshcolors,
  author  = {Yuksel, Cem and Keyser, John and House, Donald H.},
  title   = {{M}esh {C}olors},
  journal = {ACM Transactions on Graphics},
  volume  = {29},
  number  = {2},
  pages   = {1--11},
  year    = {2010},
  doi     = {10.1145/1731047.1731053}
}

@inproceedings{oechsle2019texturefields,
  author    = {Oechsle, Michael and Mescheder, Lars and Niemeyer, Michael and Strauss, Thilo and Geiger, Andreas},
  title     = {{T}exture {F}ields: {L}earning {T}exture {R}epresentations in {F}unction {S}pace},
  booktitle = {2019 IEEE/CVF International Conference on Computer Vision (ICCV)},
  publisher = {IEEE},
  pages     = {4530--4539},
  year      = {2019},
  doi       = {10.1109/ICCV.2019.00463}
}

@article{tancik2020fourier,
  author  = {Tancik, Matthew and Srinivasan, Pratul P. and Mildenhall, Ben and Fridovich-Keil, Sara and Raghavan, Nithin and Singhal, Utkarsh and Ramamoorthi, Ravi and Barron, Jonathan T. and Ng, Ren},
  title   = {{F}ourier {F}eatures {L}et {N}etworks {L}earn {H}igh {F}requency {F}unctions in {L}ow {D}imensional {D}omains},
  journal = {Advances in Neural Information Processing Systems},
  volume  = {33},
  pages   = {7537--7547},
  year    = {2020},
  note    = {arXiv:2006.10739}
}

@article{mueller2022instant,
  author  = {M{\"u}ller, Thomas and Evans, Alex and Schied, Christoph and Keller, Alexander},
  title   = {{I}nstant Neural Graphics Primitives with a Multiresolution Hash Encoding},
  journal = {ACM Transactions on Graphics},
  volume  = {41},
  number  = {4},
  pages   = {1--15},
  year    = {2022},
  doi     = {10.1145/3528223.3530127}
}

@inproceedings{koestler2022intrinsic,
  author    = {Koestler, Lukas and Grittner, Daniel and Moeller, Michael and Cremers, Daniel and L{\"a}hner, Zorah},
  title     = {{I}ntrinsic {N}eural {F}ields: {L}earning {F}unctions on {M}anifolds},
  booktitle = {Computer Vision -- ECCV 2022},
  publisher = {Springer Nature Switzerland},
  pages     = {622--639},
  year      = {2022},
  doi       = {10.1007/978-3-031-20086-1_36}
}

@inproceedings{mahajan2024meshfeat,
  author    = {Mahajan, Mihir and Hofherr, Florian and Cremers, Daniel},
  title     = {{M}esh{F}eat: {M}ulti-resolution {F}eatures for {N}eural {F}ields on {M}eshes},
  booktitle = {Computer Vision -- ECCV 2024},
  publisher = {Springer Nature Switzerland},
  pages     = {268--285},
  year      = {2024},
  doi       = {10.1007/978-3-031-73397-0_16}
}

@inproceedings{xiang2021neutex,
  author    = {Xiang, Fanbo and Xu, Zexiang and Hasan, Milos and Hold-Geoffroy, Yannick and Sunkavalli, Kalyan and Su, Hao},
  title     = {{N}eu{T}ex: {N}eural {T}exture {M}apping for {V}olumetric {N}eural {R}endering},
  booktitle = {Proceedings of the IEEE/CVF Conference on Computer Vision and Pattern Recognition (CVPR)},
  publisher = {IEEE},
  pages     = {7115--7124},
  year      = {2021},
  doi       = {10.1109/CVPR46437.2021.00704}
}

@article{wang2026texf,
  author  = {Wang, Jianqiang and Hou, Junhui and Ren, Siyu and Lin, Weiyao and Wang, Wenping},
  title   = {Beyond {UV} Mapping: Mesh Texture Compression via Surface-Aligned Texture Fields},
  journal = {arXiv preprint arXiv:2609.23606},
  year    = {2026}
}

@article{he2026accelerating,
  author  = {He, Zhewen and Hu, Junyi and Fang, Yi},
  title   = {Accelerating {HKTex} without Mesh Eigensystems: Local Unfolding and Randomized Thermal Features},
  journal = {arXiv preprint arXiv:2609.14105},
  year    = {2026}
}

@misc{du2026compact,
  author = {Du, Zhicheng and Ma, Lan},
  title  = {Fitting Compact Heat Kernel Textures}
}

@inproceedings{zhang2024gaussianimage,
  author    = {Zhang, Xinjie and Ge, Xingtong and Xu, Tongda and He, Dailan and Wang, Yan and Qin, Hongwei and Lu, Guo and Geng, Jing and Zhang, Jun},
  title     = {{G}aussian{I}mage: 1000 {FPS} Image Representation and Compression by {2D} {G}aussian Splatting},
  booktitle = {Computer Vision -- ECCV 2024},
  publisher = {Springer Nature Switzerland},
  pages     = {327--345},
  year      = {2024},
  doi       = {10.1007/978-3-031-72673-6_18}
}

@inproceedings{zhang2025imagegs,
  author    = {Zhang, Yunxiang and Li, Bingxuan and Kuznetsov, Alexandr and Jindal, Akshay and Diolatzis, Stavros and Chen, Kenneth and Sochenov, Anton and Kaplanyan, Anton and Sun, Qi},
  title     = {{I}mage-{GS}: {C}ontent-{A}daptive Image Representation via {2D} {G}aussians},
  booktitle = {Proceedings of the Special Interest Group on Computer Graphics and Interactive Techniques Conference Conference Papers},
  publisher = {ACM},
  pages     = {1--11},
  year      = {2025},
  doi       = {10.1145/3721238.3730596}
}

@inproceedings{rong2025gstex,
  author    = {Rong, Victor and Chen, Jingxiang and Bahmani, Sherwin and Kutulakos, Kiriakos N. and Lindell, David B.},
  title     = {{GS}tex: {P}er-{P}rimitive Texturing of {2D} {G}aussian Splatting for Decoupled Appearance and Geometry Modeling},
  booktitle = {Proceedings of the Winter Conference on Applications of Computer Vision (WACV)},
  publisher = {IEEE},
  pages     = {3508--3518},
  year      = {2025},
  doi       = {10.1109/WACV61041.2025.00346}
}

@inproceedings{huang2025drk,
  author    = {Huang, Yi-Hua and Lin, Ming-Xian and Sun, Yang-Tian and Yang, Ziyi and Lyu, Xiaoyang and Cao, Yan-Pei and Qi, Xiaojuan},
  title     = {Deformable Radial Kernel Splatting},
  booktitle = {2025 IEEE/CVF Conference on Computer Vision and Pattern Recognition (CVPR)},
  publisher = {IEEE},
  pages     = {21513--21523},
  year      = {2025},
  doi       = {10.1109/CVPR52734.2025.02004}
}

@article{orzan2008diffusion,
  author  = {Orzan, Alexandrina and Bousseau, Adrien and Winnem{\"o}ller, Holger and Barla, Pascal and Thollot, Jo{\"e}lle and Salesin, David},
  title   = {{D}iffusion Curves: A Vector Representation for Smooth-Shaded Images},
  journal = {ACM Transactions on Graphics},
  volume  = {27},
  number  = {3},
  pages   = {1--8},
  year    = {2008},
  doi     = {10.1145/1399504.1360691}
}

@article{johnson2019billion,
    author  = {Jeff Johnson and Matthijs Douze and Herv{\'e} J{\'e}gou},
    title   = {Billion-Scale Similarity Search with {GPUs}},
    journal = {IEEE Transactions on Big Data},
    volume  = {7},
    number  = {3},
    pages   = {535--547},
    year    = {2019}
}

@misc{jakob2022mitsuba3,
    author = {Wenzel Jakob and S{\'e}bastien Speierer and Nicolas Roussel
              and Merlin Nimier-David and Delio Vicini and Tizian Zeltner
              and Baptiste Nicolet and Miguel Crespo and Vincent Leroy
              and Ziyi Zhang},
    title  = {{Mitsuba 3} Renderer},
    year   = {2022},
    url    = {https://mitsuba-renderer.org}
}

@incollection{levy2023least,
  title={Least squares conformal maps for automatic texture atlas generation},
  author={L{\'e}vy, Bruno and Petitjean, Sylvain and Ray, Nicolas and Maillot, J{\'e}rome},
  booktitle={Seminal Graphics Papers: Pushing the Boundaries, Volume 2},
  pages={193--202},
  year={2023}
}

@inproceedings{sander2001texture,
  title={Texture mapping progressive meshes},
  author={Sander, Pedro V and Snyder, John and Gortler, Steven J and Hoppe, Hugues},
  booktitle={Proceedings of the 28th annual conference on Computer graphics and interactive techniques},
  pages={409--416},
  year={2001}
}

@article{sheffer2005abf++,
  title={ABF++: fast and robust angle based flattening},
  author={Sheffer, Alla and L{\'e}vy, Bruno and Mogilnitsky, Maxim and Bogomyakov, Alexander},
  journal={ACM Transactions on Graphics (ToG)},
  volume={24},
  number={2},
  pages={311--330},
  year={2005},
  publisher={ACM, New York, NY, USA}
}

@article{li2018optcuts,
  title={Optcuts: Joint optimization of surface cuts and parameterization},
  author={Li, Minchen and Kaufman, Danny M and Kim, Vladimir G and Solomon, Justin and Sheffer, Alla},
  journal={ACM transactions on graphics (TOG)},
  volume={37},
  number={6},
  pages={1--13},
  year={2018},
  publisher={ACM, New York, NY, USA}
}

@article{knodt2023joint,
  title={Joint UV optimization and texture baking},
  author={Knodt, Julian and Pan, Zherong and Wu, Kui and Gao, Xifeng},
  journal={ACM Transactions on Graphics},
  volume={43},
  number={1},
  pages={1--20},
  year={2023},
  publisher={ACM, New York, NY}
}

@article{zhang2025texverse,
  title={Texverse: A universe of 3d objects with high-resolution textures},
  author={Zhang, Yibo and Zhang, Li and Ma, Rui and Cao, Nan},
  journal={arXiv preprint arXiv:2508.10868},
  year={2025}
}
}

\end{document}